\ifdefined\pdfminorversion
  \input{glyphtounicode}
\fi
\documentclass[11pt,letterpaper]{article}
\usepackage{clear}
\newif\ifprojectlinks
\projectlinkstrue
\title{CLEAR: Combining Scene Changes and Action Trajectories for Robot Control}
\author{Jingxin Wang, Mingya Liu, Zhihao Xie, Junchao Huang, Feifan Huang, Shucheng Tu, Yan Xia, Li Jiang, Xinting Hu}
\date{}
\hypersetup{pdfsubject={Robot manipulation and world-action models}}
\begin{document}

% The paths share endpoints, just as the two executions in Figure 1 do.
\newcommand{\clearmark}{%
  \begin{tikzpicture}[x=1pt,y=1pt,baseline=0pt,line cap=round,line join=round]
    \draw[effblue,line width=2.15pt] (3,2) .. controls (9,2) and (9,15) .. (18,15)
      .. controls (24,15) and (25,11) .. (32,11);
    \draw[actorange,line width=2.15pt] (3,2) .. controls (11,2) and (10,0) .. (17,0)
      .. controls (24,0) and (26,11) .. (32,11);
    \filldraw[fill=white,draw=clearblue,line width=1.75pt] (3,2) circle (2.4);
    \fill[clearblue] (32,11) circle (3.1);
    \filldraw[effblue,draw=white,line width=.7pt] (18,15) circle (2.45);
    \filldraw[actorange,draw=white,line width=.7pt] (17,0) circle (2.45);
  \end{tikzpicture}\hspace{5pt}%
  {\sffamily\bfseries\fontsize{20}{20}\selectfont\textcolor{effblue}{CL}\textcolor{actorange}{EAR}}}
\newcommand{\profilelink}[2]{\href{#1}{\sffamily\bfseries #2\,\raisebox{.2ex}{\scriptsize$\nearrow$}}}
\newcommand{\aff}[1]{\textsuperscript{\normalfont\color{effblue}#1}}

\thispagestyle{empty}
\pdfbookmark[0]{CLEAR}{paper}
\vspace*{-37pt}
\noindent\clearmark\hfill
\ifprojectlinks
  \raisebox{2pt}{\small\hypersetup{urlcolor=coverlink}
    \profilelink{https://github.com/Jason2Wang07/CLEAR}{GitHub}\hspace{15pt}%
    \profilelink{https://huggingface.co/Jason2Jason/CLEAR}{Hugging Face}}%
\fi
\par\vspace{10pt}
\begin{tcolorbox}[enhanced,frame hidden,colback=coverpaper,boxrule=0pt,
  arc=8pt,boxsep=0pt,left=18pt,right=18pt,top=17pt,bottom=17pt,
  before skip=0pt,after skip=0pt]
  \centering
  {\color{clearblue}\fontsize{21}{24}\selectfont
   \textbf{CLEAR:} Combining Scene Changes and\\
   Action Trajectories for Robot Control\par}
  \vspace{10pt}
  {\fontsize{10.6}{14.5}\selectfont\bfseries
  Jingxin Wang\aff{1,*}\quad Mingya Liu\aff{1,*}\quad Zhihao Xie\aff{2}\quad
  Junchao Huang\aff{3}\quad Feifan Huang\aff{1}\\
  Shucheng Tu\aff{3}\quad Yan Xia\aff{1}\quad Li Jiang\aff{3}\quad Xinting Hu\aff{1,\(\dagger\)}\par}
  \vspace{6pt}
  {\fontsize{9.4}{12.6}\selectfont
   \aff{1}University of Science and Technology of China\qquad
   \aff{2}Huazhong University of Science and Technology\\
   \aff{3}The Chinese University of Hong Kong, Shenzhen\par}
  \vspace{4pt}
  {\footnotesize\color{muted}\aff{*}Equal contribution\qquad\aff{\(\dagger\)}Corresponding author\par}
  \vspace{8pt}
  {\color{paperrule}\hrule height .45pt}
  \vspace{8pt}
  \begin{minipage}{\linewidth}
    \fontsize{10.25}{13.5}\selectfont
    World-action models guide robot control by anticipating how a scene will change. However, similar visual transitions can arise from trajectories with different motion paths, orientation changes, and gripper timing. Learning to reconstruct future observations therefore does not ensure that the resulting representation captures how the change is carried out. We introduce \textbf{CLEAR}, which combines representations of scene changes and action trajectories. Its geometry-regularized effect space encourages transitions with similar scene changes to have nearby effect representations. Differences between frozen current and future visual features define the similarity reference, adding relational supervision beyond reconstruction. An effect-conditioned ActionVAE learns action-trajectory representations from demonstrations. Through effect-guided policy learning, the policy predicts an effect, decodes it into future visual features, and uses dense transition features to predict an action latent that conditions a flow-matching expert. CLEAR achieves average success rates of 99.1\% across the four LIBERO task suites and 93.86\% / 90.92\% under RoboTwin clean / randomized evaluation, respectively. 
On three real-world tasks with deliberately diverse demonstration trajectories, CLEAR achieves 68.9\% average success and reduces mean successful execution time by 43.6--45.5\% relative to $\pi_{0.5}$.

  \end{minipage}
\end{tcolorbox}

\vspace{17pt}
\begin{minipage}{\linewidth}
    \centering
    \includegraphics[width=0.90\textwidth]{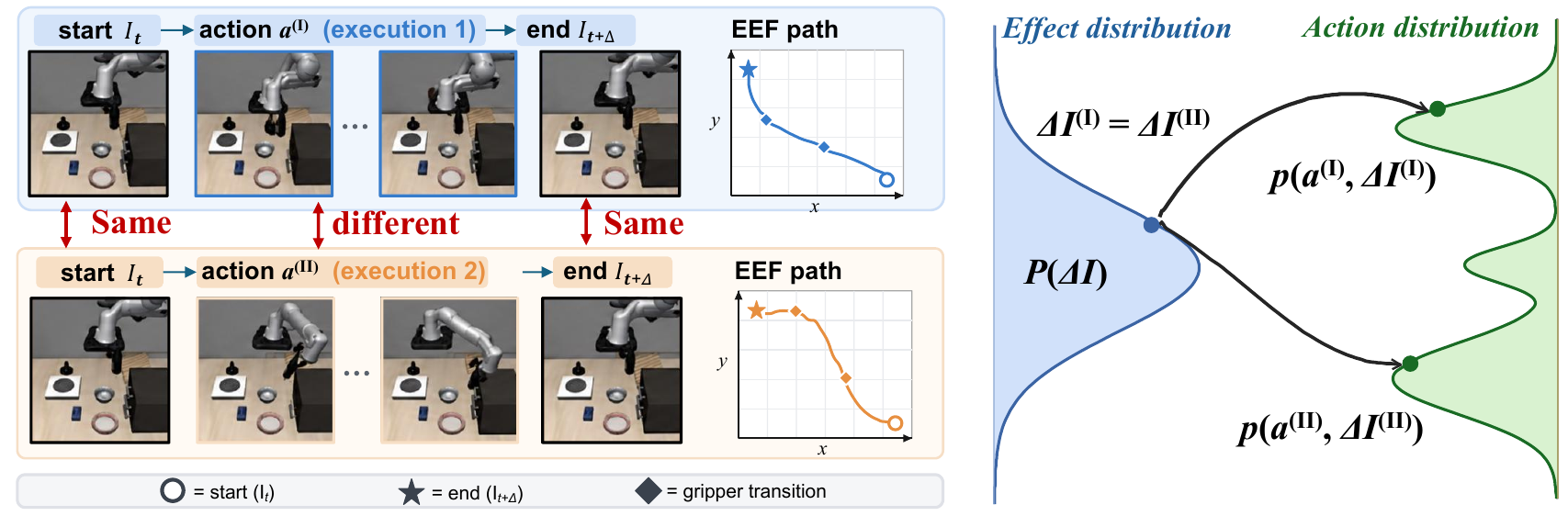}
    \captionsetup{hypcap=false}
    \captionof{figure}{\textbf{Endpoint-similar, execution-different windows.} (a) Two executions share endpoints but differ in intermediate motion.
(b) Conditional densities $p(z_e \mid I_t,I_{t+\Delta})$ and
$p(z_a \mid z_e,s_t)$ illustrate a shared effect compatible with distinct
action latents. Curves are schematic, not empirical estimates or the
model's learned Gaussian posteriors.}
    \label{fig:map}
\end{minipage}
\clearpage

\section{Introduction}
\label{sec:introduction}
World Action Models (WAMs) incorporate future prediction into policy learning, enabling action generation to exploit anticipated scene changes. One line of work predicts the future in observation space, where the resulting frames are decoded into actions, used as subgoals, or generated jointly with the actions~\citep{uni_pi_2023,gr1_2024,vpp_2025,motus_2025,worldvla_2025,xwam_2026,cosmos_policy_2026}. This instantiation can be computationally expensive when iterative denoising over high-dimensional video latents is repeatedly required during control. Feature-space WAMs instead move prediction into a compact visual-feature space: they learn a low-dimensional \emph{transition representation} that summarizes the change from the current observation to a future observation, and expose it to the action generator, thereby retaining an explicit future at a fraction of the cost of video generation~\citep{lawam_2026,lda1b_2026,rlawm_2026,wala_2026,modar_2026,forewam_2026}. These transition representations are supervised by future observation features or by reconstruction residuals, and are therefore viewed as a description of \emph{what happened} in the scene---the effect of an interaction.

However, even when starting from similar initial states and ending at similar endpoints, trajectories can differ in their motion paths, their orientation changes, and the timing of their gripper operations. Therefore, the map from transition to execution is one-to-many (Figure~\ref{fig:map}), and the resulting ambiguity can impair action reconstruction, motivating the incorporation of trajectory information into these representations.

Learning a trajectory-level representation is not itself the main challenge: prior work has long compressed demonstrations into plan or skill latents~\citep{lynch2019lmp,pertsch2020spirl,zhao2023learning}, while recent methods learn continuous trajectory latents jointly with policies~\citep{cat_2026} or optimize trajectory latents at test time~\citep{mvista-4D} or constrain such latents using both trajectories and future observations~\citep{edar_2026}. Nevertheless, simply adding an action representation to a feature-space WAM introduces two difficulties. First, the action representation can re-encode the scene change that the effect representation already carries, so the two require an explicit division of labor. The action side should explain the residual trajectory variation left by the effect. Second, the complete action sequence is available only at training time, so the residual trajectory information must be recovered at deployment from the current observation, the predicted effect and the anticipated future.

 We introduce \textbf{CLEAR}, which decouples the transition representation into a geometry-regularized \emph{effect representation}  $z_{\mathrm{e}}$ and a trajectory-supervised \emph{action representation}  $z_{\mathrm{a}}$. The effect representation is learned from current--future observations to encode scene changes, but future reconstruction alone does not constrain the neighborhood relations among different transitions. We therefore align the local neighborhoods of the effect space with a reference given by differences between frozen current and future visual features, so that similar transitions remain neighbors in both spaces. The action representation is instead produced by an effect-conditioned ActionVAE trained on complete action trajectories. At inference time, the policy predicts an effect, decodes it into future visual features, and infers the action representation from task semantics, the current state, and the dense visual transitions between current and predicted features. The predicted future features and the action representation then jointly condition a flow-matching action expert. At deployment, the policy uses current observations, robot state, and the instruction, without access to ground-truth future observations or demonstrated trajectories.

We evaluate CLEAR on LIBERO~\citep{libero}, RoboTwin~\citep{robotwin}, and three real-world Franka tasks, and analyze both the neighborhood structure of its effect space and the trajectory information encoded by its action representation. CLEAR achieves an average success rate of 99.1\% across the four LIBERO task suites and 93.86\% under the RoboTwin clean setting. On real-world tasks trained with deliberately varied intermediate trajectories, CLEAR reaches 68.9\% average success, compared with 54.4\% for $\pi_{0.5}$ and 46.7\% for LaWAM, while shortening successful executions. Representation analyses show that neighborhood regularization improves local agreement with the visual-transition reference, and that trajectory probes recover more execution information from the action representation than from prior transition representations.

\Needspace{6\baselineskip}
Our contributions are threefold:
\begin{itemize}
    \item \textbf{Geometry-regularized effect representations.}
    We augment future-feature reconstruction with neighborhood alignment based on frozen visual-feature differences, using transition-similarity supervision to organize the local geometry of the effect space.

    \item \textbf{Effect-conditioned action representations and policy learning.}
    We learn an action representation from complete demonstrated trajectories and use it as an intermediate policy prediction target, connecting effect prediction, anticipated visual transitions, action-latent prediction, and action generation.

    \item \textbf{Control evaluation and representation analysis.}
    We evaluate CLEAR on LIBERO, RoboTwin, and real-world tasks with diverse demonstration trajectories, and examine the distinct roles of its two representations through neighborhood-preservation analysis and trajectory-execution probing.
\end{itemize}

\section{Related Work}
\label{gen_inst}
\textbf{World Action Model.} World action models (WAMs) introduce environment dynamics prediction into robot policies, enabling action generation to exploit anticipated futures~\citep{uni_pi_2023,gr1_2024,vpp_2025,motus_2025,worldvla_2025,xwam_2026}. One family of WAMs keeps future prediction and action generation within a single generative stream, operating either in pixel space or in the generative latent space of a video model~\citep{motus_2025,worldvla_2025,xwam_2026,cosmos_policy_2026}. These models provide explicit predictions of future observations, but can incur the cost of iterative generation during action inference and retain visual details irrelevant to control. A complementary line of work retains future prediction only as a training-time objective or an internal-layer constraint, removing the need for explicit future generation at inference~\citep{fastwam_2026,flare_2025,frappe_2026}. Feature-space world action models reduce the burden of visual prediction by operating in a compact visual-feature space rather than reconstructing pixels~\citep{lda1b_2026,rlawm_2026,wala_2026,modar_2026}.  LaWAM further trains a policy to predict a representation of an observation transition and decode it into future patches that condition an action expert~\citep{lawam_2026}. Building on this efficient feature-space prediction framework, we structure the transition representation as a geometry-regularized \emph{effect representation} and a trajectory-supervised \emph{action representation}, so that both scene changes and action trajectories guide control.

\noindent \textbf{Latent Action Model.} Latent action models (LAMs) encode observation transitions from unlabeled videos into latent actions that serve as pseudo-action supervision for policy pretraining. Existing approaches typically combine inverse dynamics modeling with future reconstruction to capture transition information~\citep{lapo,lapa}, while more action-centric representations are encouraged through disentanglement of task-relevant factors, cross-view reconstruction, structured latent constraints, or alignment with action-policy features~\citep{univla_2025,mvplam_2026,aclam_2026,alam_2026,rotvla_2026,lara_2026}. Beyond visual transitions, latent representations can also be learned directly from executable trajectories by compressing action segments into skills or trajectory plans~\citep{pertsch2020spirl,lynch2019lmp,tap_2022}, using temporal autoencoding or jointly modeling action reconstruction and environment-conditioned visual consequences~\citep{mvista-4D,edar_2026}. Our framework treats scene changes and action trajectories as complementary interfaces: the effect latent $z_{\mathrm{e}}$ encodes scene changes and is organized by the neighborhood geometry of visual transitions, whereas the action latent $z_{\mathrm{a}}$ is supervised by ground-truth action trajectories rather than induced from unlabeled video. The policy distills both latents and uses them to generate executable action chunks.

\section{Methods}
\label{headings}
\begin{figure}[!htbp]
    \centering
    \includegraphics[width=\textwidth]{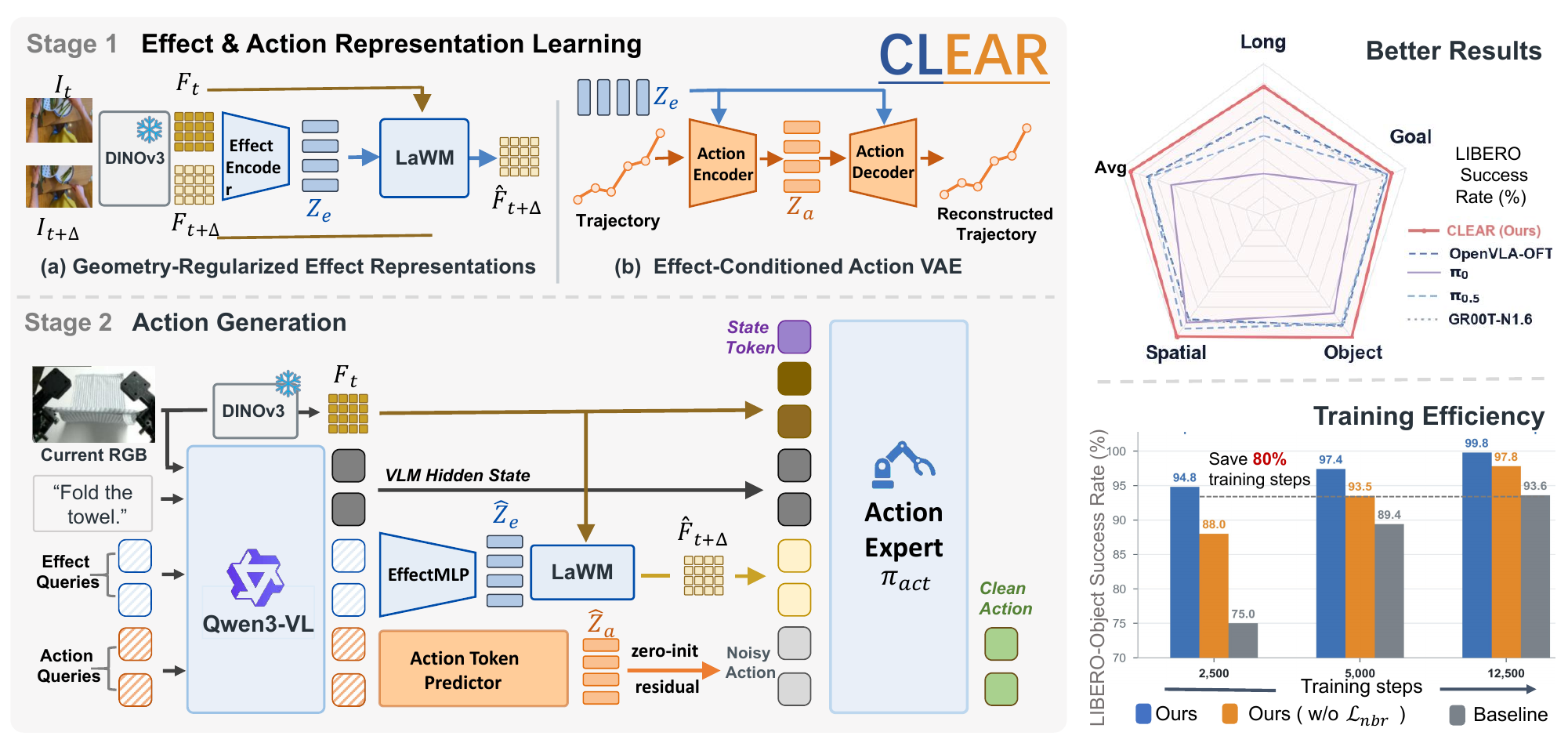}
    \caption{
    \textbf{Overview of our effect--action architecture.}
    \textbf{Stage 1} learns (a) the effect representation, then (b) the ActionVAE
    with the effect encoder fixed; $z_e,z_a$ are reconstruction samples.
     \textbf{Stage 2} trains the policy by distilling both Stage~1 teachers' frozen targets $z_e^\star$, $q_a^\star$ to predict
    $\widehat z_e$, future features $\widehat F_{t+\Delta}$, and an action-latent
    distribution whose mean $\widehat z_a$ conditions the expert.
    }
    \label{fig:architecture}
\end{figure}

\subsection{Overall Architecture}
\label{sec:clear-overview}

Given the current observation $I_t$, robot state $s_t$, and language
instruction $\ell$, our goal is to generate an action chunk
$A_t \in \mathbb{R}^{H \times d_a}$, where $H$ is the number of control
commands and $d_a$ is the dimension of each command. The chunk spans a
physical interval $\Delta$.

A frozen visual encoder maps the current and future observations to
$F_t$ and $F_{t+\Delta}$. Stage~1 learns effect and action representations of scene changes and
action trajectories from future observations and demonstrated trajectories. Stage~2 trains the model to predict these
representations from current information to condition a flow-matching action
expert (Figure~\ref{fig:architecture}).

\paragraph{Stage 1: learning effect and action representations.}
An \emph{effect encoder} takes $F_t$ and $F_{t+\Delta}$ and encodes their
visual transition into an effect latent $z_e$. Following LaWAM~\citep{lawam_2026}, we use \emph{latent world model} (LaWM), denoted
by $W_\omega$, to combine $F_t$ with $z_e$ to reconstruct
the future features. This reconstruction teaches the effect latent to
describe scene changes. We further apply neighborhood regularization to
encourage similar scene changes to have nearby effect codes.

We then fix the effect encoder and train the \emph{effect-conditioned
ActionVAE}. Its action encoder compresses the
demonstrated chunk $A_t$ into an action latent $z_a$, and its action
decoder reconstructs the trajectory. Both are conditioned on the current
state $s_t$ and the effect encoder's posterior mean $z_e^\star$, so that
$z_a$ encodes action trajectories given the effect. After training,
the two encoders are frozen as teachers: their effect mean $z_e^\star$
and action posterior $q_a^\star$ supervise Stage~2. Representation learning is detailed in Section~\ref{sec:clear-action}.

\paragraph{Stage 2: representation distillation and policy learning.}
We train the policy by distilling both frozen Stage~1 teachers while
learning action generation from demonstrations. Qwen3-VL processes the current image and
instruction to provide task context. The \emph{Effect MLP} predicts an
effect $\widehat z_e$, which LaWM combines with current visual features to anticipate
the future. The \emph{Action Latent Predictor} uses this anticipated
transition, together with the current state and task context, to infer
an action-latent distribution $p_\theta^a$. Its mean and the predicted future features then condition the flow-matching \emph{Action Expert} to
generate an action  $\widehat A_t$. 
The policy follows
\begin{equation}
\begin{gathered}
\widehat z_e=\pi_e(I_t,\ell),\quad \widehat F_{t+\Delta}=W_\omega(F_t,\widehat z_e),\\
p_\theta^a=\pi_a(I_t,\ell,F_t,\widehat F_{t+\Delta},s_t,\widehat z_e),\\
\widehat A_t=\pi_{\mathrm{act}}(I_t,s_t,\ell,\widehat F_{t+\Delta},\widehat z_a).
\end{gathered}
\label{eq:clear-stage2-effect-overview}
\end{equation}
where $\widehat z_a = \mathbb{E}_{p_\theta^a}[z_a]$. The $\pi$ interfaces include VLM processing and suppress fixed embodiment
and horizon arguments. Future observations and demonstrations provide
training targets; deployment requires only $I_t,s_t,\ell$.
Section~\ref{sec:clear-policy} details the distillation objectives and
policy training.

\subsection{Effect-Conditioned Action Representations}
\label{sec:clear-action}

In \textbf{Stage~1}, we first train the effect encoder and world decoder
$W_\omega$ jointly, then fix both and train the effect-conditioned
ActionVAE. Both posterior encoders are frozen before Stage~2.

\paragraph{Effect Learning.} Accurate future reconstruction does not ensure that similar scene
changes have nearby effect latents. The effect encoder observes the
current and future features, and the world decoder reconstructs the
future from the current features and a posterior sample:
\begin{equation}
z_e\sim q_{\phi_e}(\cdot\mid F_t,F_{t+\Delta}),\quad \widetilde F_{t+\Delta}=W_\omega(F_t,z_e).
\label{eq:clear-effect-reconstruction}
\end{equation}
Following the neighborhood-matching principle of t-SNE~\citep{vandermaaten2008tsne},
we use frozen visual-feature differences as the reference for transition
similarity.
For each transition $i$, we construct two neighborhood distributions
over the same set of comparable transitions, excluding $i$ itself.
The visual reference distribution $p_i^V$ is computed from visual-transition
distances, while $p_i^E$ is computed from distances between effect
posterior means. In both spaces, closer transitions receive higher
probability. We train the effect encoder to match the visual reference:
\begin{equation}
\mathcal{L}_{\mathrm{nbr}}
=\mathbb{E}_i\!\left[
D_{\mathrm{KL}}\!\left(
\operatorname{sg}(p_i^V)\,\|\,p_i^E
\right)\right].
\label{eq:clear-neighborhood-loss}
\end{equation}
The expectation averages anchors with valid candidate sets. Descriptor
construction, affinities, and candidate sampling are detailed in
Appendix~\ref{sec:clear-neighborhood-details}.
Effect learning combines this alignment with future-feature reconstruction,
state-change prediction, and variational regularization. The full objective
is given in Appendix~\ref{sec:clear-priors}.

\paragraph{ActionVAE.} The ActionVAE encodes complete demonstrated chunks $A_t$, conditioned on
the current state and frozen effect mean, $c_t=[s_t;z_e^\star]$:
\begin{equation}
z_a\sim q_{\phi_a}(\cdot\mid A_t,c_t),\quad \widetilde A_t=D_{\psi_a}(z_a,c_t).
\label{eq:clear-action-posterior}
\end{equation}
Reconstruction supervises motion and gripper commands, with variational
regularization on the posterior. We then freeze the action encoder and
decoder, which provide the teacher targets
\begin{equation}
z_e^\star=\operatorname{sg}(\mu_e(F_t,F_{t+\Delta})),\quad q_a^\star=\operatorname{sg}(q_{\phi_a}(\cdot\mid A_t,c_t)).
\label{eq:clear-stage1-overview}
\end{equation}
Here $z_e^\star$ is the effect posterior mean, $q_a^\star$ is the action
posterior distribution, and $z_a^\star=\mathbb{E}_{q_a^\star}[z_a]$ is its
mean. In contrast, $z_e,z_a$ in the reconstruction equations denote
posterior samples. The operator $\operatorname{sg}$ stops gradients through
teacher targets. Stage~2 matches the effect mean and action posterior,
retaining the frozen ActionVAE decoder for auxiliary trajectory supervision.
Appendix~\ref{sec:clear-priors} gives the objectives and posterior parameterization.

\subsection{Effect-Guided Policy Learning}
\label{sec:clear-policy}

\textbf{Stage~2} combines distillation from the frozen Stage~1 teachers
with action-policy training. Qwen3-VL~\citep{qwen3vl} processes $I_t,\ell$
with learnable effect and action queries $Q_e,Q_{\mathrm{plan}}$, producing
query features $H_e,H_{\mathrm{plan}}$ and vision-language tokens.
The subscript ``plan'' names the action-query stream, not a separate
latent.

\paragraph{Effect distillation.}
The effect head $g_e$ (the Effect MLP in Figure~\ref{fig:architecture})
maps $H_e$ to the predicted effect, which the world decoder uses to
predict future features:
\begin{equation}
\widehat z_e=g_e(H_e),\quad \widehat F_{t+\Delta}=W_\omega(F_t,\widehat z_e).
\label{eq:clear-policy-effect-main}
\end{equation}
The effect distillation loss $\mathcal{L}_e$ matches $\widehat z_e$ to
the frozen teacher mean $z_e^\star$, using the fixed normalization in
Appendix~\ref{sec:clear-normalization}. The future-feature loss $\mathcal{L}_f$
matches $\widehat F_{t+\Delta}$ to the observed features $F_{t+\Delta}$.

\paragraph{Action distillation and conditioning.}
A dense transition predictor fuses current features, predicted future
features, and their difference at each patch location into spatial
transition tokens. The VLM output $H_{\mathrm{plan}}$, conditioned on
$s_t$ and $\widehat z_e$, cross-attends to these tokens to predict an
action-latent distribution, whose mean is used for action generation:
\begin{equation}
p_\theta^a=g_a(H_{\mathrm{plan}},F_t,\widehat F_{t+\Delta},s_t,\widehat z_e),\quad \widehat z_a=\mathbb{E}_{p_\theta^a}[z_a].
\label{eq:clear-policy-action-main}
\end{equation}
Thus instruction information enters $g_a$ through $H_{\mathrm{plan}}$.
The action distillation loss $\mathcal{L}_a$ matches $p_\theta^a$ to the
frozen posterior $q_a^\star$ through posterior matching and mean regression
toward $z_a^\star$. It also includes auxiliary trajectory reconstruction
through the frozen ActionVAE decoder. Distribution and loss details are in
Appendix~\ref{sec:clear-distribution}.

A learned adapter maps the predicted mean $\widehat z_a$ to an additive residual on the
noisy-action embeddings (tokens), which encode the noisy chunk and flow time.
The expert also receives vision-language tokens from Qwen3-VL and
projections of $s_t$, $F_t$, and $\widehat F_{t+\Delta}$
(Figure~\ref{fig:architecture}).
Predictor and adapter details are given in
Appendices~\ref{sec:clear-prediction-details} and~\ref{sec:clear-readout}.

\paragraph{Joint policy training.}
We combine both distillation objectives with conditional flow
matching~\citep{lipman2023flow} and future-feature supervision:
\begin{equation}
\mathcal{L}_{\mathrm{policy}}
=\mathcal{L}_{\mathrm{FM}}+\lambda_e\mathcal{L}_e
+\lambda_a\mathcal{L}_a+\lambda_f\mathcal{L}_f.
\label{eq:clear-policy-objective}
\end{equation}
The $\mathcal{L}_e$ and $\mathcal{L}_a$ terms distill the Stage~1 representations.
The flow-matching loss $\mathcal{L}_{\mathrm{FM}}$ trains action generation
from noisy demonstration chunks. Appendices~\ref{sec:clear-distribution}
and~\ref{sec:clear-training-pipeline} give the loss definitions, weights,
and conditioning curriculum that progressively enables flow-loss gradients
to reach the action predictor.
At inference, the expert generates an action chunk from noise while holding
the predicted context and action latent fixed.

\section{Experiments}
\label{others}
\subsection{Experimental Setup}
\label{sec:experimental-setup}

\textbf{Benchmark and Evaluation.}
We evaluate on LIBERO~\citep{libero} and
RoboTwin~2.0~\citep{robotwin}. LIBERO comprises four evaluation
suites---Spatial, Object, Goal, and Long (LIBERO-10)---with ten tasks per
suite and 50 rollouts per task using the benchmark-provided initial states.
RoboTwin evaluation covers 50 bimanual tasks,
with 100 rollouts per task under each of the clean and randomized conditions.
We report task-averaged success rates, averaging the four suite scores for
LIBERO and reporting the two conditions separately for RoboTwin.
Evaluation-seed statistics are provided in Appendix~\ref{sec:seed-evaluation}.
We compare against VLA policies, latent-action-based methods, and world-action
models (Tables~\ref{tab:libero} and~\ref{tab:robotwin-selected}), with
LaWAM~\citep{lawam_2026} as the primary architectural baseline.

\noindent\textbf{Implementation Details.}
We use Qwen3-VL-2B-Instruct with frozen DINOv3 ViT-B/16 features and
32-dimensional effect and action latents. Each benchmark uses one
multitask policy initialized from its released LaWAM SFT checkpoint.
LIBERO finetuning uses Original demonstrations for 25k additional updates with global batch
256. For RoboTwin tasks, we use the merged RoboTwin demonstrations for 50k additional
updates with global batch 1,024. Both Stage-1 teachers are trained on 1.2 s windows and reused in Stage 2 for 0.4 s LIBERO (8 steps, 20 Hz) and 1.2 s RoboTwin (36 steps, 30 Hz) chunks. Optimizer settings, phase schedules, and checkpoint selection are detailed
in Appendix~\ref{sec:clear-training-pipeline}.

\subsection{Robot Manipulation Performance}
\textbf{LIBERO.}
CLEAR reaches a 99.1\% average and
matches or improves upon LaWAM on every suite (Table~\ref{tab:libero}). The
largest gain occurs on Long, with gains also on Goal, Object, and Spatial. Moreover,
extending LaWAM training by 25,000 updates does not reproduce the gain,
suggesting that it does not arise from additional optimization alone.

\begin{table*}[!htbp]
\centering
\small
\begin{tabularx}{\textwidth}{l *{5}{>{\centering\arraybackslash}X}}
\toprule
Method & Long & Goal & Object & Spatial & Average \\
\midrule
\groupheader{mainstreambg}{Mainstream VLA}
OpenVLA-OFT \citep{openvla_oft_2025} & 94.5 & 97.9 & 98.4 & 97.6 & 97.1 \\
$\pi_0$ \citep{pi0_2024} & 88.4 & 94.4 & 96.8 & 98.0 & 94.4 \\
$\pi_{0.5}$ \citep{pi05_2025} & 92.4 & 98.0 & 98.2 & 98.8 & 96.9 \\
GR00T-N1.6 \citep{grootn16_2025} & 94.4 & 97.5 & 98.5 & 97.7 & 97.0 \\
\groupheader{latentbg}{Latent Action Based Methods}
$\pi_{0}$ + EDAR \citep{edar_2026} & 94.2 & 96.8 & 99.2 & 98.2 & 97.1 \\
UniVLA \citep{univla_2025} & 92.0 & 95.6 & 96.8 & 96.5 & 95.2 \\
Mantis \citep{mantis_2025} & 94.2 & 94.4 & 99.2 & 98.8 & 96.7 \\
VLA-JEPA \citep{vla_jepa_2026} & 95.8 & 97.2 & 99.6 & 96.2 & 97.2 \\
\groupheader{pixelbg}{Mainstream WAM}
Motus \citep{motus_2025} & \secondbest{97.6} & 96.6 & \secondbest{99.8} & 96.8 & 97.7 \\
LingBot-VA \citep{lingbot_va_2026} & \textbf{98.5} & 97.2 & 99.6 & 98.5 & 98.5 \\
Fast-WAM \citep{fastwam_2026} & 95.2 & 97.0 & \textbf{100.0} & 98.2 & 97.6 \\
LaWAM  \citep{lawam_2026} & 97.0 & \secondbest{98.4} & 99.6 & \secondbest{99.4} & \secondbest{98.6} \\
LaWAM (+25k steps) \citep{lawam_2026} & 96.6 & 97.0 & \secondbest{99.8} & 99.2 & 98.2 \\
\midrule
\rowcolor{clearbg}
\textbf{CLEAR} & \secondbest{97.6} & \textbf{98.8} & \textbf{100.0} & \textbf{99.8} & \textbf{99.1} \\
\bottomrule
\end{tabularx}
\caption{\textbf{Success rates (\%) on the four LIBERO task suites.}
CLEAR achieves an average success rate of 99.1\%, including 100.0\%
on LIBERO-Object. LaWAM (+25k steps) denotes LaWAM with 25,000
additional training steps. Bold and underlined values denote the best
and second-best distinct scores in each column, including ties.}
\label{tab:libero}
\end{table*}

\noindent\textbf{RoboTwin.}
CLEAR achieves 93.86\% success under clean evaluation and 90.92\%
under randomized evaluation, improving on LaWAM by 1.22 and 1.12
percentage points, respectively (Table~\ref{tab:robotwin-selected}).
It attains the highest clean average and ties LingBot-VA for the
highest randomized average among the compared methods.

\begin{table*}[!htbp]
  \centering
  \renewcommand{\arraystretch}{1.18}
  \resizebox{\textwidth}{!}{%
    \begin{tabular}{@{}l cc cc cc cc cc cc cc@{}}
      \toprule
      Task
        & \multicolumn{2}{c}{Fast-WAM}
        & \multicolumn{2}{c}{GigaWorld-Policy}
        & \multicolumn{2}{c}{LingBot-VA}
        & \multicolumn{2}{c}{$\pi_{0.5}$}
        & \multicolumn{2}{c}{Motus}
        & \multicolumn{2}{c}{LaWAM}
        & \multicolumn{2}{c}{\textbf{CLEAR}} \\
      \cmidrule(lr){2-3}
      \cmidrule(lr){4-5}
      \cmidrule(lr){6-7}
      \cmidrule(lr){8-9}
      \cmidrule(lr){10-11}
      \cmidrule(lr){12-13}
      \cmidrule(lr){14-15}
        & Clean & Rand.
        & Clean & Rand.
        & Clean & Rand.
        & Clean & Rand.
        & Clean & Rand.
        & Clean & Rand.
        & Clean & Rand. \\
      \midrule
      Lift Pot & \hBest \textbf{100} & \hBest \textbf{100} & \hBest \secondbest{98} & \hBest 98 & \hBest \textbf{100} & \hBest \textbf{100} & \hA 96 & \hC 85 & \hA 96 & \hBest \secondbest{99} & \hBest \textbf{100} & \hBest \secondbest{99} & \hBest \textbf{100} & \hBest 98 \\
      Move Can Pot & \hA \secondbest{95} & \hB \secondbest{92} & \hD 76 & \hD 78 & \hA 93 & \hA \textbf{93} & \hLow 51 & \hLow 55 & \hLow 34 & \hD 74 & \hBest \textbf{98} & \hA \textbf{93} & \hBest \textbf{98} & \hA \textbf{93} \\
      Move Stapler Pad & \hC 84 & \hE 63 & \hB 92 & \hC 82 & \hLow 59 & \hD 71 & \hLow 56 & \hLow 42 & \hC 83 & \hC \secondbest{85} & \hA \secondbest{94} & \hC \textbf{87} & \hA \textbf{96} & \hC 83 \\
      Pick Diverse Bottles & \hC 81 & \hB \secondbest{88} & \hC 82 & \hE 70 & \hA \secondbest{93} & \hC 87 & \hC 81 & \hD 71 & \hB 90 & \hB \textbf{91} & \hB 91 & \hB \secondbest{88} & \hA \textbf{96} & \hD 80 \\
      Place Dual Shoes & \hB 88 & \hB \secondbest{88} & \hA 96 & \hC 84 & \hA 94 & \hC 81 & \hD 75 & \hD 75 & \hA 93 & \hC 87 & \hBest \secondbest{98} & \hA \textbf{94} & \hBest \textbf{100} & \hA \textbf{94} \\
      \multicolumn{15}{c}{$\cdots$\quad(10 selected tasks; 50 tasks in total)} \\
      Place Object Scale & \hC 83 & \hB \secondbest{88} & \hB 88 & \hD 80 & \hBest \textbf{98} & \hC 87 & \hC 86 & \hD 80 & \hB 88 & \hC 85 & \hA 95 & \hB \secondbest{88} & \hA \secondbest{96} & \hB \textbf{91} \\
      Place Shoe & \hA 97 & \hBest \secondbest{98} & \hBest 98 & \hA 96 & \hBest \secondbest{99} & \hA 97 & \hB 92 & \hA 93 & \hBest \secondbest{99} & \hA 97 & \hBest \textbf{100} & \hBest \textbf{100} & \hBest \secondbest{99} & \hBest \textbf{100} \\
      Press Stapler & \hBest \textbf{98} & \hBest \textbf{100} & \hA \secondbest{96} & \hA 96 & \hC 82 & \hB 88 & \hC 87 & \hC 83 & \hA 93 & \hBest \secondbest{98} & \hBest \textbf{98} & \hA 97 & \hA \secondbest{96} & \hBest \textbf{100} \\
      Rotate QRcode & \hA \secondbest{95} & \hA 94 & \hB 90 & \hC 84 & \hB 92 & \hA \secondbest{95} & \hB 89 & \hC 87 & \hB 89 & \hD 73 & \hA 94 & \hB 89 & \hA \textbf{96} & \hBest \textbf{98} \\
      Stack Blocks Two & \hBest \textbf{100} & \hBest \textbf{100} & \hBest \textbf{100} & \hA 94 & \hBest \textbf{100} & \hBest \secondbest{99} & \hA 97 & \hBest \textbf{100} & \hBest \textbf{100} & \hBest 98 & \hBest \textbf{100} & \hA 97 & \hBest \secondbest{99} & \hBest \secondbest{99} \\
      \midrule
      \textbf{Average (50 tasks)}
        & 91.98 & \secondbest{90.52}
        & 86.36 & 85.04
        & 91.50 & \textbf{90.92}
        & 82.74 & 76.76
        & 88.66 & 87.02
        & \secondbest{92.64} & 89.80
        & \textbf{93.86} & \textbf{90.92} \\
      \bottomrule
    \end{tabular}%
  }
    \caption{\textbf{RoboTwin results on selected tasks.}
    Success rates (\%) under clean (Clean) and randomized (Rand.) settings.
    Ten selected tasks are shown; averages are computed over all 50 tasks,
    with full per-task results in the appendix.
    Bold and underlined values indicate the best and second-best results
    within each setting, respectively.}
  \label{tab:robotwin-selected}
\end{table*}

\clearpage

\subsection{Real-World Experiments}
\label{sec:real-world}

\begin{figure}[!h]
    \centering
    \includegraphics[width=\textwidth]{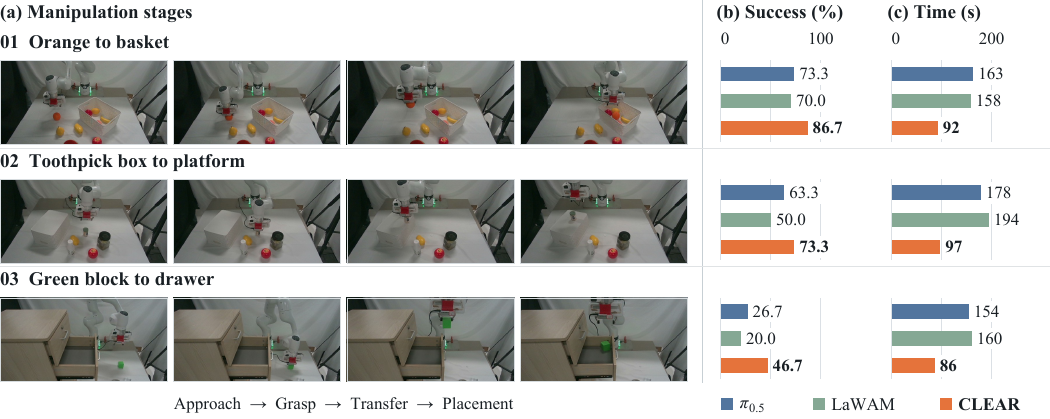}
    \caption{\textbf{Real-world manipulation tasks and performance.}
    (a) Four manipulation stages for each task.
    (b) Success across 30 trials per method and task.
    (c) Mean physical execution time, computed over successful episodes only.}
    \label{fig:real-world-recordings}
\end{figure}

\noindent\textbf{Setup and trajectory diversity.}
We evaluate a Franka arm at 20\,Hz on the three placement tasks in
Figure~\ref{fig:real-world-recordings}. Each task uses 30 successful
demonstrations with deliberately varied intermediate paths, including
detours and different approach directions before grasping. This probes
execution ambiguity while preserving task outcomes. We compare CLEAR
with $\pi_{0.5}$~\citep{pi05_2025} and LaWAM~\citep{lawam_2026} using
the same data and initial scenes. Policies use the main external and
wrist views. Each policy is finetuned for 30k steps per task:
$\pi_{0.5}$ starts from its base checkpoint; LaWAM and CLEAR start from
their LIBERO checkpoints. CLEAR trains Stage-1
teachers on real-world demonstrations before finetuning, and predicts
eight actions per chunk (0.4\,s). Each method is evaluated in 30 trials
per task with a 200\,s timeout (Appendix~\ref{sec:real-world-details}).

\begin{table}[!htbp]
\centering
\begin{minipage}{\originalcolumnwidth}
    \centering\small
    \setlength{\tabcolsep}{3pt}
    \begin{tabular*}{\linewidth}{@{\extracolsep{\fill}}lrrr@{}}
        \toprule
        Method & SR (\%) $\uparrow$ & Time (s) $\downarrow$ & Saved $\uparrow$ \\
        \midrule
        $\pi_{0.5}$ & 54.4 & 165.0 & --- \\
        LaWAM & 46.7 & 170.7 & $-3.4\%$ \\
        \rowcolor{clearbg}
        CLEAR (ours) & \textbf{68.9} & \textbf{91.7} & \textbf{44.4\%} \\
        \bottomrule
    \end{tabular*}
    \caption{\textbf{Aggregate real-world results.}
    Success rates and successful-episode mean times are averaged equally
    across tasks. Time saved is relative to $\pi_{0.5}$;
    per-task results are in Figure~\ref{fig:real-world-recordings}.}
    \label{tab:real-world-results}
\end{minipage}
\end{table}

\noindent\textbf{Success and execution time.}
Figure~\ref{fig:real-world-recordings} reports per-task results;
Table~\ref{tab:real-world-results} summarizes overall performance.
CLEAR achieves 68.9\% average success, versus 54.4\% for $\pi_{0.5}$
and 46.7\% for LaWAM. Averaging the three task means over
\emph{successful episodes only}, its physical execution time is
91.7\,s, versus 165.0\,s and 170.7\,s for the two baselines:
reductions of 44.4\% and 46.3\%, respectively. Times include pauses
and corrective motions.

\noindent\textbf{Behavior under diverse trajectories.}
The baselines often hesitate, pause, and make oscillatory corrections,
prolonging successful executions. In the drawer task, arm contact can
push the large drawer closed and prevent placement. CLEAR's higher
success and shorter executions are consistent with modeling action
trajectories alongside intended scene changes, although the drawer remains
challenging (14/30 successful trials).

\clearpage
\subsection{Component Ablations}
\label{sec:component-ablations}

\begin{figure}[!htbp]
    \centering
    \includegraphics[width=.67\linewidth]{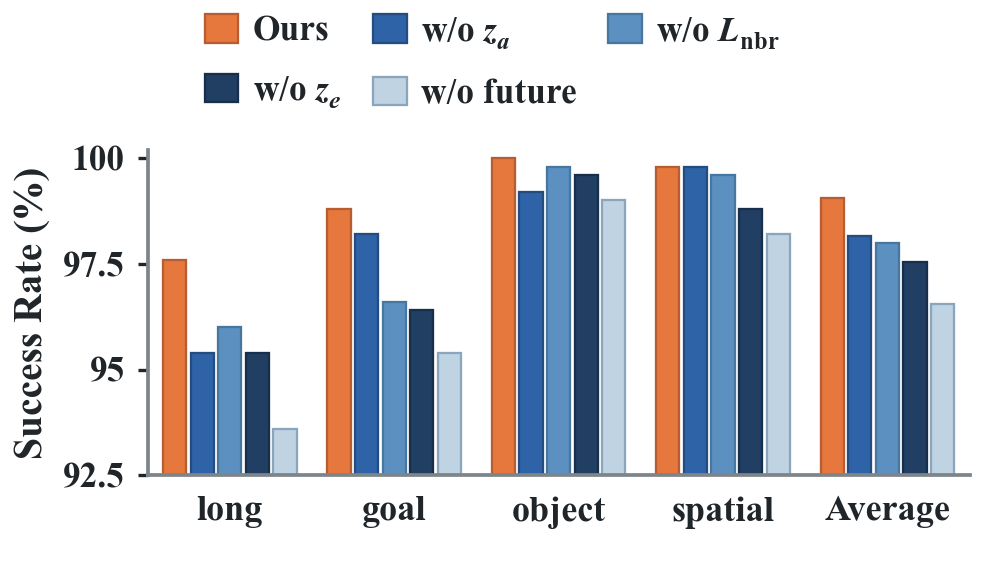}
    \caption{\textbf{Component ablations on LIBERO.}
    Full CLEAR is compared with removing $z_a$, the neighborhood loss
    $\mathcal{L}_{\mathrm{nbr}}$, $z_e$, or the entire future-prediction
    branch (w/o future). Averages weight the four suites equally;
    Table~\ref{tab:component-suite-results} lists the same five variants.}
    \label{fig:libero-component-ablations}
\end{figure}

\noindent\textbf{Role of the effect representation $z_e$.}
Figure~\ref{fig:libero-component-ablations} separates the contribution
of the effect latent from that of the full future-prediction branch.
Removing $z_e$ reduces average success from 99.05\% to 97.55\%.
Removing the entire future-prediction branch, including $z_e$, causes
a larger drop to 96.55\%. The decrease is most pronounced on Long:
success falls from 97.6\% to 95.4\% and 93.6\%, respectively.
These results support both an explicit representation of scene changes
and its use in anticipating future observations, particularly for
long-horizon control.

\noindent\textbf{Role of the action representation $z_a$.}
Removing action-latent prediction and conditioning reduces average
success to 98.15\%, even with effect-guided future prediction retained.
Retaining the action branch but removing effect conditioning from both
ActionVAE encoder and decoder lowers success further to 96.20\%, with
network size and training budget matched. This is 2.85 points below
full CLEAR and 1.95 points below removing the action branch, supporting
effect-conditioned trajectory learning beyond simply adding an action
representation. Appendix~\ref{sec:action-design-ablation} reports this
comparison and the predictor-design ablations.

\noindent\textbf{Effect conditioning in ActionVAE.}
Removing $z_e$ from both the Stage-1 ActionVAE encoder and decoder,
while retaining robot-state conditioning and the action branch with
matched network size and training budget, reduces success to 96.20\%.
This is 2.85 percentage points below full CLEAR (99.05\%) and 1.95 below the variant without the action branch (98.15\%), with decreases
on all four suites (Appendix~\ref{sec:action-design-ablation}).
Thus, adding trajectory supervision alone does not ensure a gain:
conditioning the teacher on the effect is consequential for downstream
control in this setting.

\noindent\textbf{Role of neighborhood regularization $\mathcal{L}_{\mathrm{nbr}}$.}
Keeping both representation branches and the policy architecture while
removing only the neighborhood loss lowers average success from 99.05\%
to 98.00\%. Long decreases from 97.6\% to 96.0\%, and Goal from 98.8\%
to 96.6\%. Thus, neighborhood regularization contributes to downstream
control in the complete CLEAR model, in addition to improving effect-space
geometry (Table~\ref{tab:effect_neighborhoods}). Its influence on learning
speed is examined separately in Section~\ref{sec:efficiency-transfer}.
Appendix~\ref{sec:ablation-protocols} gives the intervention definitions
and suite-level results.

\clearpage
\subsection{Representation Analysis}
\label{sec:representation_analysis}

\textbf{Neighborhood Preservation in Effect Latent.}
To verify whether manifold regularization organizes effect latents by
visual-transition similarity, we examine local-neighbor preservation.
We evaluate 2,975 non-overlapping transitions from 650 held-out LIBERO
episodes across 130 tasks. The effect encoders use identical
architecture, data, seed, and 40-epoch schedule, differing only in the
neighborhood loss $\mathcal{L}_{\mathrm{nbr}}$. Overlap@5 is the fraction
of five nearest scene-change neighbors also retrieved in effect space.

Regularization improves within-task Overlap@5 from 61.18\% to 63.77\%
(Table~\ref{tab:effect_neighborhoods}), with gains on 100 of 130 tasks
(Appendix~\ref{sec:effect-neighborhood-evaluation}). It also improves context-matched overlap from 39.10\% to 43.98\% and local distance-rank correlation from 0.372 to 0.517. Thus, regularization better preserves DINOv3-defined local transition geometry across tasks and similar starting contexts. Definitions and aggregation details appear in Appendix~\ref{sec:effect-neighborhood-evaluation}.

\begin{table}[!htbp]
\centering
\begin{minipage}{\originalcolumnwidth}
    \centering
    \small
    \begin{tabular*}{\linewidth}{@{\extracolsep{\fill}}lcc@{}}
        \toprule
        Metric & w/o $\mathcal{L}_{\mathrm{nbr}}$ & Ours \\
        \midrule
        Overlap@5: within task     & 61.18 & \textbf{63.77} \\
        Overlap@5: global          & 14.39 & \textbf{18.20} \\
        Overlap@5: context matched & 39.10 & \textbf{43.98} \\
        $\rho_{\mathrm{local}}$    & 0.372 & \textbf{0.517} \\
        \bottomrule
    \end{tabular*}
   \caption{\textbf{Matched-budget representation ablation on LIBERO.}
    Overlap@5~is reported as a percentage; $\rho_{\mathrm{local}}$
    denotes within-task Spearman correlation.
    Higher values indicate better neighborhood preservation.}
    \label{tab:effect_neighborhoods}
\end{minipage}
\end{table}

\noindent\textbf{Action Latent Semantic Probe.} To verify whether the action latent captures execution beyond endpoint displacement, we probe frozen representations for intermediate motion. At 20 Hz, a 0.4-s window yields eight waypoints. We subtract the straight position path and shortest orientation interpolation to the endpoint so performance reflects deviations from a direct endpoint path; targets retain residuals and gripper displacements from initial width. Ridge (L2-regularized linear regression) and an MLP predict these 50D targets from state plus one latent. We evaluate 1,941 windows from 16 Stage-2 training episodes across eight tasks, held out from probe fitting; evaluation is in-distribution. Details appear in Appendix~\ref{sec:execution-probe-details}.

Action latents perform best for teacher and predicted representations with both probes (Appendix~\ref{sec:execution-probe-details}, Table~\ref{tab:execution_probe}). For predicted latents, Ridge $R^2$ increases from LaWAM's 0.1769 to 0.3417 on all eight tasks, while MLP $R^2$ rises from 0.3017 to 0.4275. These matched-width results show that path and gripper information is more accessible from the action latent than from state, effect, or LaWAM latents, and remains accessible after policy prediction.

\subsection{Learning Efficiency and Transfer}
\label{sec:efficiency-transfer}

\begin{figure}[!htbp]
    \centering
    \includegraphics[width=.49\linewidth]{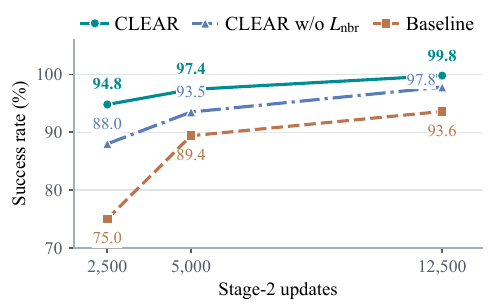}
    \caption{\textbf{Policy learning efficiency on LIBERO-Object.}
    CLEAR with and without $\mathcal{L}_{\mathrm{nbr}}$, retaining both
    representation branches, and the original baseline.
    Stage-1 training costs are excluded.}
    \label{fig:effect-training-efficiency}
\end{figure}

\noindent\textbf{Learning efficiency.}
Figure~\ref{fig:effect-training-efficiency} compares full CLEAR with
the same model trained without $\mathcal{L}_{\mathrm{nbr}}$ and the
original baseline. At 2,500,
5,000, and 12,500 Stage-2 updates, CLEAR reaches 94.8\%, 97.4\%, and
99.8\% success, versus 88.0\%, 93.5\%, and 97.8\% without the
neighborhood loss. Removing only this loss slows convergence, with
the largest gap of 6.8 percentage points early in training.
CLEAR also exceeds the original baseline's
93.6\% at 12,500 updates using only 2,500 updates (80\% fewer).
Section~\ref{sec:component-ablations} reports the corresponding
suite-level control results.
Representation-training costs are excluded
(Appendix~\ref{sec:efficiency-protocol}).

\noindent\textbf{Cross-dataset transfer.}
To assess whether the action representation transfers across datasets,
we reuse the frozen RoboTwin-trained ActionVAE and train the downstream
policy on LIBERO Original, using fixed embodiment and temporal
adapters. Without finetuning the teacher, the policy achieves
96.55\% average success across the four LIBERO suites, supporting
action-teacher reuse with downstream policy adaptation. Protocols and
suite-level results are in Appendix~\ref{sec:additional-ablation-comparisons}.

\par

\FloatBarrier
\section{Conclusion}
\label{sec:conclusion}
We presented CLEAR, which couples geometry-regularized effect representations
with trajectory-supervised action representations to guide robot control.
CLEAR achieves 99.1\% average success on LIBERO, 93.86\% under RoboTwin's
clean setting, and 68.9\% across three real-world tasks with diverse
demonstration trajectories, where it also shortens successful executions.
Representation analyses and component ablations support the complementary
roles of effect structure and trajectory information. The learning-efficiency
study shows faster Stage-2 learning for CLEAR on LIBERO-Object, while
cross-dataset experiments support reusing a frozen action teacher with
downstream policy adaptation. By coupling scene-change prediction with trajectory learning, CLEAR improves robot control in simulation and the real world.

\section{Limitations}
\label{sec:limitations}
Our real-world evaluation currently focuses on three manipulation tasks
on a single Franka platform. Future work will extend CLEAR to more diverse
tasks, environments, and robot embodiments. In particular, we will study
how effect and action representations transfer across robots with different
control interfaces and camera configurations, and how they adapt to changes
in objects and demonstration styles. Such evaluations would help
characterize the reusable structure of scene changes and the execution
details that need task-specific adaptation.

The current framework learns its effect and action teachers before policy
training. Future work will explore more efficient teacher adaptation and
reuse across datasets to simplify deployment in new settings. We also plan
to investigate additional sensory cues, such as tactile or force feedback,
for effect learning. Combining these cues with visual transitions could
capture interaction properties beyond visible scene changes and provide
richer conditions for learning the action trajectories that realize an
intended outcome. We will assess these extensions through joint evaluation
of teacher preparation cost, adaptation efficiency, and downstream control
performance.

\clearpage
\begingroup
  \fontsize{9.5}{11.5}\selectfont
  \setlength{\bibsep}{3pt plus 1pt minus .5pt}
  \pdfbookmark[1]{References}{references}
  \bibliographystyle{ieeenat_fullname}
  \bibliography{main}
\endgroup
\clearpage
\appendix
% Only the entries after the marker in main.toc belong to the appendix.
\pdfbookmark[0]{Appendices}{appendices}
\section*{Appendices}
\begingroup
\makeatletter
\setlength{\parskip}{0pt}
\setlength{\parindent}{0pt}
\hypersetup{linkcolor=clearblue,linktoc=all}
\newif\ifappendixentry
\let\standardcontentsline\contentsline
\def\contentsline#1#2#3#4{\ifappendixentry\standardcontentsline{#1}{#2}{#3}{#4}\fi}
\newcommand{\startappendices}{\appendixentrytrue}
\renewcommand*\l@section[2]{%
  \par\addvspace{10pt}\begingroup
  \setlength{\@tempdima}{25pt}%
  \noindent{\bfseries\large #1\hfill #2}\par\nobreak
  \vspace{3pt}{\color{paperrule}\hrule height .45pt}\nobreak\vspace{3pt}
  \endgroup}
\renewcommand*\l@subsection[2]{%
  \begingroup
  \hypersetup{linkcolor=ink}%
  \fontsize{10.5}{14.6}\selectfont
  \renewcommand\@dotsep{6.5}%
  \@dottedtocline{2}{25pt}{30pt}{#1}{#2}
  \endgroup}
\@starttoc{toc}
\makeatother
\endgroup
\addtocontents{toc}{\protect\startappendices}
\clearpage

\section{Supplementary Method Details}
\label{sec:clear-supplement}

\subsection{Notation}
\label{sec:clear-notation}

\begin{table*}[!htbp]
\centering
\small
\setlength{\tabcolsep}{5pt}
\renewcommand{\arraystretch}{1.18}
\begin{tabular}{@{}>{\raggedright\arraybackslash}p{0.30\textwidth}>{\raggedright\arraybackslash}p{\dimexpr0.70\textwidth-2\tabcolsep\relax}@{}}
\toprule
Symbol & Definition \\
\midrule
$t,\Delta$ & Decision time and physical duration of a chunk.\\
$H,d_a$ & Number of action samples in a chunk and dimension of each command.\\
$A_t\in\mathbb{R}^{H\times d_a}$ & Normalized action chunk after the dataset's temporal preprocessing.\\
$I_t,I_{t+\Delta},s_t,\ell$ & Current/future images, current robot state, and instruction.\\
$F_t,F_{t+\Delta}\in\mathbb{R}^{P\times C}$ & Frozen DINOv3 patch features; $P$ positions and $C$ channels.\\
$d_e,d_z$ & Effect and action latent dimensions, both 32.\\
$q_{\phi_e},q_{\phi_a}$ & Effect and conditional-action posteriors used for representation learning.\\
$\mu_e,\sigma_e^2;\mu_a,\sigma_a^2$ & Posterior means and diagonal variances, not standard deviations.\\
$z_e,z_a$ & Latent samples encoding scene changes and action trajectories.\\
$z_e^\star,q_a^\star,z_a^\star$ & Frozen effect mean, action posterior, and its mean $z_a^\star=\mathbb{E}_{q_a^\star}[z_a]$.\\
$\widetilde F,\widetilde A$ & Reconstructions obtained from posterior samples.\\
$\mathcal{N}_e,u_e^\star,\widehat u_e$ & Fixed effect normalization, normalized teacher mean, and predicted normalized code.\\
$\pi_e,\pi_a,\pi_{\mathrm{act}}$ & Complete prediction paths, including VLM processing.\\
$g_e=\mathcal{N}_e^{-1}\circ f_e$ & Effect head on $H_e$, including restoration to native coordinates.\\
$\widehat z_e$ & Predicted effect restored to native world-model coordinates.\\
$\widehat F_{t+\Delta}$ & Policy-driven future features, not a ground-truth future.\\
$p_\theta^a,\widehat\mu_a,\widehat\sigma_a^2$ & Predicted action-latent Gaussian and its parameters.\\
$\widehat z_a=\widehat\mu_a$ & Predicted action latent; conditions expert embeddings through $R_\xi$.\\
$Q_e,Q_{\mathrm{plan}}$ & Learnable effect and action queries supplied to the VLM.\\
$H_e,H_{\mathrm{plan}},H_{\mathrm{sem}}$ & VLM outputs for effect queries, action queries, and vision-language context.\\
$T,Q^{(l)}$ & Dense transition memory and action-query states at decoder layer $l$.\\
$A^\tau,X_a^\tau$ & Noisy action chunk and its latent-conditioned expert embeddings (tokens).\\
$b,b_p^{\mathrm{pos}}$ & Embodiment identifier and spatial positional embedding; unrelated quantities.\\
$R_\xi,v_\eta$ & Action-latent residual adapter and action velocity network.\\
$\tau\in[0,1]$ & Flow interpolation time, distinct from the physical horizon $\Delta$.\\
$\epsilon_e,\epsilon_a,\epsilon$ & Independent effect-latent, action-latent, and action-flow Gaussian noise.\\
$\operatorname{sg}$ & Stop-gradient; when applied to a Gaussian, it freezes its parameters.\\
\bottomrule
\end{tabular}
\caption{Notation used throughout the main paper and supplementary material.}
\label{tab:clear-notation}
\end{table*}

The image notation suppresses camera indices. A $256\times256$ image
produces a $16\times16$ grid of DINOv3 patch features. We distinguish
the physical chunk duration $\Delta$ from the flow interpolation time
$\tau$. Teacher posterior means are deterministic targets; latent samples
are used during variational representation learning.

\subsection{Neighborhood Construction}
\label{sec:clear-neighborhood-details}

\paragraph{Visual-transition descriptors.}
For transition $i$ and patch $p$, we form a residual between normalized
frozen visual features:
\begin{equation}
\begin{gathered}
r_{i,p}=\operatorname{sg}\bigl[\mathcal{U}(F_{t+\Delta,i,p})-\mathcal{U}(F_{t,i,p})\bigr],\\
\mathcal{U}(x)=\frac{x}{\|x\|_2+\varepsilon},\qquad\varepsilon>0.
\end{gathered}
\label{eq:clear-visual-descriptor}
\end{equation}
Current and future images use matching preprocessing and patch ordering;
CLS and register tokens are excluded. We project the flattened residual
onto a fixed PCA basis $U\in\mathbb{R}^{PC\times d_r}$:
\begin{equation}
\begin{gathered}
v_i=U^\top\bigl(\operatorname{vec}(r_i)-m_r\bigr),\quad e_i=\frac{v_i}{s_V+\varepsilon},\\
s_V=\sqrt{\frac{1}{N_{\mathrm{tr}}d_r}\sum_{i=1}^{N_{\mathrm{tr}}}\|v_i\|_2^2}.
\end{gathered}
\label{eq:clear-pca-details}
\end{equation}
The mean $m_r$, PCA basis $U$, and scalar scale $s_V$ are estimated from
training residuals and then frozen. Scalar RMS scaling preserves relative
variation across PCA coordinates. The resulting descriptor provides a
reference for visual-transition similarity; it is not a calibrated measure
of physical change.

\paragraph{Dissimilarities and candidate sets.}
We compare visual descriptors with a Huber dissimilarity and effect
posterior means with a normalized squared Euclidean distance:
\begin{equation}
\begin{gathered}
\rho_1(x)=\begin{cases}\tfrac12x^2,&|x|\le1,\\|x|-\tfrac12,&|x|>1,\end{cases}\\
d^V_{ij}=\frac{1}{d_r}\sum_{c=1}^{d_r}\rho_1(e_{i,c}-e_{j,c}),\; d^E_{ij}
=
\frac{\|\mu_{e,i}-\operatorname{sg}(\bar\mu_{e,j})\|_2^2}{d_e}.
\end{gathered}
\label{eq:clear-distance-details}
\end{equation}
For anchor \(i\), \(\mathcal M_i\) contains all training windows matching its task ID, view, and duration, excluding itself and same-episode windows sharing any frame. In Eq.~\eqref{eq:clear-candidate-details}, \(k_V=16\), \(k_E=8\); \(R_{\mathrm{mid}}\) and \(R_{\mathrm{far}}\) each sample eight references without replacement from visual-distance rank fractions \([0.30,0.60)\) and \([0.70,0.95)\), respectively:
\begin{equation}
\mathcal{C}_i=\mathcal{N}_{k_V}^{V}(i)\cup\mathcal{N}_{k_E}^{E}(i)\cup\mathcal{R}_{\mathrm{mid}}(i)\cup\mathcal{R}_{\mathrm{far}}(i).
\label{eq:clear-candidate-details}
\end{equation}
The union is deduplicated without refill. Random samples are fixed per anchor within each epoch and resampled across epochs. Selection is non-differentiable.
\paragraph{Affinity alignment.}
We adapt the Gaussian/Student-$t$ affinity matching of
t-SNE~\citep{vandermaaten2008tsne} to effect-encoder regularization.
Our distributions are normalized per anchor over sampled candidates;
standard t-SNE uses symmetric joint distributions normalized over all pairs.
Let \(h_i=\max(0.30\,d^V_{i,(16)},10^{-6})\), with ranks computed in \(\mathcal M_i\). We fix \(\gamma\) to the median eighth-neighbor RMS distance across anchors in the initial LaWAM latent bank, using the same eligibility rules. For \(j\in\mathcal C_i\), define

\begin{equation}
\begin{gathered}
p^V_{ij}=\frac{\exp[-(d^V_{ij})^2/(2h_i^2)]}{\sum_{k\in\mathcal{C}_i}\exp[-(d^V_{ik})^2/(2h_i^2)]},\\
p^E_{ij}=\frac{(1+d^E_{ij}/\gamma^2)^{-1}}{\sum_{k\in\mathcal{C}_i}(1+d^E_{ik}/\gamma^2)^{-1}},\\
\mathcal{L}_{\mathrm{nbr}}=\frac{\sum_{i\in\mathcal{B}_{\mathrm{valid}}}D_{\mathrm{KL}}\bigl(\operatorname{sg}(p_i^V)\,\|\,p_i^E\bigr)}{|\mathcal{B}_{\mathrm{valid}}|}.
\end{gathered}
\label{eq:clear-affinity-details}
\end{equation}
Here $\mathcal{B}_{\mathrm{valid}}$ contains anchors for which the
candidate set and bandwidth are defined. Here \(\bar\mu_{e,j}\) denotes a cached reference mean; gradients pass only through current-anchor means.
Since $d^E$ already denotes a squared distance, it enters the Student-$t$
affinity without a second squaring.

\subsection{Representation Reconstruction and Priors}
\label{sec:clear-priors}

Both encoders use diagonal Gaussian posteriors. For $k\in\{e,a\}$,
suppressing the conditioning inputs, we write
\begin{equation}
\begin{gathered}
q_{\phi_k}=\mathcal{N}(\mu_k,\operatorname{diag}(\sigma_k^2)),\\
z_k=\mu_k+\sigma_k\odot\epsilon_k,\quad\epsilon_k\sim\mathcal{N}(0,I).
\end{gathered}
\label{eq:clear-posterior-details}
\end{equation}
The effect encoder receives $(F_t,F_{t+\Delta})$. Its decoder predicts
$\widetilde F_{t+\Delta}=W_\omega(F_t,z_e)$, and its objective is
\begin{equation}
\begin{gathered}
\mathcal{L}_{\mathrm{effect}}=\mathbb{E}\bigl[\operatorname{SmoothL1}_{0.1}(\widetilde F_{t+\Delta},F_{t+\Delta})\bigr]\\
{}+\lambda_s\mathcal{L}_{\mathrm{state}}+\beta_e\mathbb{E}\bigl[D_{\mathrm{KL}}(q_{\phi_e}\,\|\,\mathcal{N}(0,I))\bigr]+\lambda_n\mathcal{L}_{\mathrm{nbr}}.
\end{gathered}
\label{eq:clear-effect-objective}
\end{equation}
The auxiliary state term supervises normalized proprioceptive changes
where the corresponding state targets are available. For a residual $x$,
the SmoothL1 convention is
\begin{equation}
\begin{gathered}
\operatorname{smooth}_{\delta}(x)=\begin{cases}x^2/(2\delta),&|x|<\delta,\\|x|-\delta/2,&|x|\ge\delta,\end{cases}\\
\operatorname{SmoothL1}_{\delta}(X,Y)=\frac{1}{|X|}\sum_j\operatorname{smooth}_{\delta}(X_j-Y_j).
\end{gathered}
\label{eq:clear-smoothl1-details}
\end{equation}
For a diagonal posterior, the unmodified standard-normal KL is
\begin{equation}
D_{\mathrm{KL}}(q\,\|\,\mathcal{N}(0,I))=\frac12\sum_{j=1}^{d}(\mu_j^2+\sigma_j^2-1-\log\sigma_j^2).
\label{eq:clear-standard-normal-kl}
\end{equation}

The ActionVAE is conditioned on
$c_t=[s_t;\operatorname{sg}(\mu_e(F_t,F_{t+\Delta}))]$.
Its encoder and decoder use feature-wise linear modulation
(FiLM)~\citep{film}: a hidden feature $h$ is transformed as
$\alpha(c_t)\odot h+b(c_t)$. Given
$\widetilde A_t=D_{\psi_a}(z_a,c_t)$, its training objective is
\begin{equation}
\mathcal{L}_{\mathrm{action\text{-}rep}}=\mathbb{E}_{q_{\phi_a}}[\mathcal{L}_{\mathrm{rec}}(\widetilde A_t,A_t)]+\beta_a\mathcal{L}_{\mathrm{KL,free}}.
\label{eq:clear-action-objective}
\end{equation}
Here $\mathcal{L}_{\mathrm{rec}}$ combines separately masked SmoothL1
losses on position, rotation-vector coordinates, and gripper width with
weights $1:1:0.5$ and threshold $0.1$. The prior is standard normal;
$\mathcal{L}_{\mathrm{KL,free}}$ denotes its KL regularizer with
$0.02$ nats of free bits per latent dimension. Posterior log-variances are
bounded to $[-6,2]$. Architecture, training budgets, and KL schedules are
given in Appendix~\ref{sec:clear-teacher-preparation}.
The two latents have complementary supervision and conditioning roles;
their statistical independence is not assumed.

\subsection{Latent Normalization}
\label{sec:clear-normalization}

The world decoder and the conditional action teacher use effect codes in
their native coordinates. The policy uses a fixed affine normalization
with coordinatewise centering $m_e$ and positive scale $r_e$:
\begin{equation}
\begin{gathered}
\mathcal{N}_e(z)=\frac{z-m_e}{r_e},\quad u_e^\star=\mathcal{N}_e(z_e^\star),\\
\mathcal{N}_e^{-1}(u)=m_e+r_e\odot u.
\end{gathered}
\label{eq:clear-effect-normalization}
\end{equation}

Division is elementwise. On RoboTwin, $z_e^\star$ comes from the frozen
geometry-regularized effect teacher trained with $\mathcal{L}_{\mathrm{nbr}}$.
We supervise its posterior mean in that teacher's native coordinates,
so $\mathcal{N}_e$ is the identity. This normalization choice concerns
coordinate scaling, not which teacher is distilled. Effect codes are
restored to the teacher's native coordinates before world-model decoding.

Action normalization $u=(z-m_a)/r_a$ transforms both posterior means and
variances:
\begin{equation}
\begin{gathered}
\mu_u=\frac{\mu_z-m_a}{r_a},\qquad\sigma_u^2=\frac{\sigma_z^2}{r_a^2},\\
\mu_z=m_a+r_a\odot\mu_u,\quad\sigma_z^2=r_a^2\odot\sigma_u^2.
\end{gathered}
\label{eq:clear-gaussian-normalization}
\end{equation}
Teacher and policy action-latent distributions are compared in the same
normalized coordinates. Trajectory reconstruction restores the predicted
action mean to the native coordinates expected by the frozen decoder.

\subsection{Effect and Action Prediction}
\label{sec:clear-prediction-details}

The VLM processes current observations, the instruction, and learnable
effect and action queries $Q_e,Q_{\mathrm{plan}}$. Writing its output
features as $\mathcal{H}_t=(H_{\mathrm{sem}},H_e,H_{\mathrm{plan}})$ gives
\begin{equation}
\begin{gathered}
\mathcal{H}_t=G_\theta(I_t,\ell;Q_e,Q_{\mathrm{plan}}),\quad\widehat u_e=f_e(H_e),\\
\widehat z_e=\mathcal{N}_e^{-1}(\widehat u_e),\quad\widehat F_{t+\Delta}=W_\omega(F_t,\widehat z_e).
\end{gathered}
\label{eq:clear-policy-effect}
\end{equation}
Thus the feature-level head $g_e=\mathcal{N}_e^{-1}\circ f_e$ restores
native effect coordinates, and the complete path satisfies
$\pi_e(I_t,\ell)=g_e(H_e)$ with $H_e$ produced by the VLM. The dense action predictor retains spatial transition
information by fusing current, future, and difference features at each
patch location:
\begin{equation}
\begin{gathered}
h_\theta(x,y,d)=g_\theta([\operatorname{LN}(x);\operatorname{LN}(y);\operatorname{LN}(d)]),\\
T_p=h_\theta(F_{t,p},\widehat F_{t+\Delta,p},\widehat F_{t+\Delta,p}-F_{t,p})+b_p^{\mathrm{pos}}.
\end{gathered}
\label{eq:clear-dense-transition}
\end{equation}
Here $g_\theta$ is a shared MLP and $b_p^{\mathrm{pos}}$ is a spatial
positional embedding. The visual inputs are detached on this predictor
branch, as specified in Appendix~\ref{sec:clear-phase-objectives}.
Conditioned action-query features attend to the transition memory $T$
through $L=3$ decoder layers:
\begin{equation}
\begin{gathered}
Q^{(0)}=\operatorname{Cond}_\theta(H_{\mathrm{plan}};s_t,\widehat z_e,b,\Delta),\\
Q^{(L)}=\operatorname{Dec}^{(L)}_\theta(Q^{(0)};K=T,V=T),\\
(\widehat\mu_a,\widehat\sigma_a^2)=f_a(\operatorname{Pool}(Q^{(L)})),\\
p_\theta^a=\mathcal{N}(\widehat\mu_a,\operatorname{diag}(\widehat\sigma_a^2)).
\end{gathered}
\label{eq:clear-policy-action}
\end{equation}
The embodiment identifier $b$ and horizon $\Delta$ specify the trajectory
interface. The predicted effect is detached before query conditioning.
The head outputs a mean and positive diagonal variances. All inputs to
this predictor are available from current information and model
predictions at deployment.

\subsection{Action-Distribution Supervision}
\label{sec:clear-distribution}

The frozen teacher distribution is
$q_a^\star=\operatorname{sg}(q_{\phi_a}(\cdot\mid A_t,c_t))$.
For teacher and predicted Gaussians in matching coordinates, forward KL is
\begin{equation}
\begin{gathered}
D_{\mathrm{KL}}(q_a^\star\,\|\,p_\theta^a)=\frac12\sum_{j=1}^{d_z}\biggl[\log\frac{\widehat\sigma_{a,j}^{2}}{\sigma_{a,j}^{\star2}}\\
{}+\frac{\sigma_{a,j}^{\star2}+(\mu_{a,j}^\star-\widehat\mu_{a,j})^2}{\widehat\sigma_{a,j}^{2}}-1\biggr].
\end{gathered}
\label{eq:clear-action-gaussian-kl}
\end{equation}
The complete action-representation loss $\mathcal{L}_a$ combines this
KL, averaged over the 32 latent dimensions, with mean regression and
trajectory reconstruction. Equation~\eqref{eq:clear-training-plan-loss}
gives their weights. The reconstruction term passes the predicted action
mean through the frozen ActionVAE decoder; gradients reach the action
predictor through this decoder despite its fixed parameters.
The teacher distribution remains detached throughout policy learning.

\subsection{Action Readout and Flow Matching}
\label{sec:clear-readout}

At inference, the action latent is the predicted Gaussian mean,
$\widehat z_a=\widehat\mu_a$. A residual adapter injects it into the
noisy-action embeddings:
\begin{equation}
X_a^\tau=\operatorname{Embed}(A^\tau,\tau)+R_\xi(\widehat z_a).
\label{eq:clear-action-residual}
\end{equation}
Here $X_a^\tau$ denotes the expert's noisy-action tokens, distinct from
both the VLM queries $Q_{\mathrm{plan}}$ and the latent $\widehat z_a$.
The adapter output matches the noisy-action embedding shape and is
initialized to zero. The Gaussian variance is trained by posterior
matching; inference does not require sampling from this Gaussian.
The teacher-to-predicted conditioning curriculum and training dropout
are specified in Appendix~\ref{sec:clear-training-pipeline}.

Let $\mathcal{C}_t=(H_{\mathrm{sem}},s_t,F_t,\widehat F_{t+\Delta})$
denote the expert context. Using a noise-to-data convention, conditional
flow matching~\citep{lipman2023flow} is written as
\begin{equation}
\begin{gathered}
A^\tau=(1-\tau)\epsilon+\tau A_t,\quad\epsilon\sim\mathcal{N}(0,I),\quad\tau\in[0,1],\\
\mathcal{L}_{\mathrm{FM}}=\mathbb{E}\bigl[\|v_\eta(A^\tau,\tau;\mathcal{C}_t,\widehat z_a)-(A_t-\epsilon)\|_F^2\bigr].
\end{gathered}
\label{eq:clear-flow-objective}
\end{equation}
The velocity network consumes the embeddings in
Eq.~\eqref{eq:clear-action-residual}. At deployment, integration from
$\tau=0$ to $1$ uses ten steps, with the predicted context and action
latent held fixed. The resulting action chunk is produced by the flow
expert; neither posterior encoder nor the ActionVAE decoder is required
at inference. Physical action horizons and temporal resampling are
described in Appendices~\ref{sec:clear-implementation}
and~\ref{sec:clear-training-pipeline}.

\section{Implementation Details}
\label{sec:clear-implementation}

We build on LaWAM~\citep{lawam_2026} with a Qwen3-VL-2B-Instruct
backbone~\citep{qwen3vl} and a frozen DINOv3 ViT-B/16
encoder~\citep{dinov3}. The DINO branch processes
$256\times256$ images into a $16\times16$ grid of patch features.
Both effect and action latents are 32-dimensional. During policy training,
the representation teachers remain frozen and their targets are cached
offline. We optimize the policy with AdamW, learning-rate warmup, and cosine
decay. Policy action chunks span 0.4\,s on LIBERO (eight actions at 20\,Hz)
and 1.2\,s on RoboTwin (36 actions at 30\,Hz). At inference, the action
predictor uses its Gaussian mean, and the flow-matching expert generates
each action chunk with ten integration steps.

\paragraph{Policy initialization and data.}
Each benchmark uses one multitask policy initialized from its released
LaWAM SFT checkpoint. LIBERO finetuning uses Original demonstrations for
25,000 additional updates with global batch 256. RoboTwin uses merged
demonstrations for 50,000 additional updates with global batch 1,024;
the W/P/E allocation is given in Appendix~\ref{sec:clear-training-pipeline}.

\paragraph{LIBERO rollout initialization.}
We use the benchmark-provided initial states. The four suites contain
40 evaluation tasks in total, yielding 2,000 rollouts per evaluated policy
and evaluation seed under the 50-rollout-per-task protocol.
The main tables report CLEAR's result for one evaluation seed. Fixed-checkpoint
variation across three evaluation seeds is summarized in
Appendix~\ref{sec:seed-evaluation}.

\paragraph{Baseline model version.}
The GR00T entry in Table~\ref{tab:libero} refers to N1.6~\citep{grootn16_2025};
the original N1 paper~\citep{grootn1_2025} describes the model family.

\clearpage
\section{Detailed RoboTwin Results}
\label{sec:robotwin-full-results}
Table~\ref{tab:robotwin-per-task-ours} reports results for all 50 tasks.
Baseline values follow LaWAM~\citep{lawam_2026}.
Each CLEAR task uses 100 trials per condition. Each average equals the number
of successful trials in that condition divided by 5,000.

\begin{table*}[!htbp]
  \centering
  \caption{Per-task success rates (\%) on RoboTwin under clean and randomized
  evaluation. Bold and underlined entries indicate the best and second-best
  distinct values within each setting, including ties. Averages use all 50 tasks.}
  \label{tab:robotwin-per-task-ours}
  \setlength{\tabcolsep}{2.8pt}
  \renewcommand{\arraystretch}{0.86}
  \resizebox{\textwidth}{!}{%
    \begin{tabular}{@{}l cc|cc|cc|cc|cc|cc|cc@{}}
      \toprule
      Task
        & \multicolumn{2}{c}{Fast-WAM}
        & \multicolumn{2}{c}{GigaWorld-Policy}
        & \multicolumn{2}{c}{LingBot-VA}
        & \multicolumn{2}{c}{$\pi_{0.5}$}
        & \multicolumn{2}{c}{Motus}
        & \multicolumn{2}{c}{LaWAM}
        & \multicolumn{2}{c}{\textbf{CLEAR}} \\
      \cmidrule(lr){2-3}
      \cmidrule(lr){4-5}
      \cmidrule(lr){6-7}
      \cmidrule(lr){8-9}
      \cmidrule(lr){10-11}
      \cmidrule(lr){12-13}
      \cmidrule(lr){14-15}
        & Clean & Rand.
        & Clean & Rand.
        & Clean & Rand.
        & Clean & Rand.
        & Clean & Rand.
        & Clean & Rand.
        & Clean & Rand. \\
      \midrule
      Adjust Bottle & \textbf{100} & \textbf{100} & \textbf{100} & \textbf{100} & \secondbest{98} & \secondbest{99} & \textbf{100} & \secondbest{99} & 89 & 93 & \textbf{100} & \textbf{100} & \textbf{100} & \textbf{100} \\
      Beat Block Hammer & \textbf{99} & \textbf{100} & 86 & 86 & \secondbest{96} & \secondbest{98} & \secondbest{96} & 93 & 95 & 88 & 90 & 93 & \secondbest{96} & 91 \\
      Blocks Ranking RGB & \textbf{100} & \textbf{100} & 92 & 96 & 98 & 96 & 92 & 85 & \secondbest{99} & 97 & 97 & \textbf{100} & \textbf{100} & \secondbest{99} \\
      Blocks Ranking Size & \secondbest{94} & \textbf{98} & 44 & 48 & \textbf{96} & 89 & 49 & 26 & 75 & 63 & 93 & 89 & 90 & \secondbest{93} \\
      Click Alarmclock & \textbf{100} & \textbf{100} & \textbf{100} & \textbf{100} & \textbf{100} & \secondbest{99} & \secondbest{98} & 89 & \textbf{100} & \textbf{100} & \textbf{100} & \textbf{100} & \textbf{100} & \textbf{100} \\
      Click Bell & \textbf{100} & \textbf{100} & \textbf{100} & \textbf{100} & \textbf{100} & \textbf{100} & \secondbest{99} & \secondbest{66} & \textbf{100} & \textbf{100} & \textbf{100} & \textbf{100} & \textbf{100} & \textbf{100} \\
      Dump Bin Bigbin & \secondbest{95} & 93 & 92 & \textbf{100} & 87 & 95 & 92 & \secondbest{97} & \secondbest{95} & 91 & \textbf{97} & 95 & 89 & \secondbest{97} \\
      Grab Roller & \textbf{100} & \textbf{100} & \textbf{100} & \textbf{100} & \textbf{100} & \textbf{100} & \textbf{100} & \textbf{100} & \textbf{100} & \textbf{100} & \textbf{100} & \textbf{100} & \textbf{100} & \textbf{100} \\
      Handover Block & \secondbest{99} & 80 & 80 & 80 & \textbf{100} & \textbf{91} & 66 & 57 & 86 & 73 & 96 & \secondbest{87} & \textbf{100} & 85 \\
      Handover Mic & \textbf{100} & \textbf{100} & 72 & 72 & 96 & 95 & 98 & 97 & 78 & 63 & 93 & \secondbest{98} & \secondbest{99} & \secondbest{98} \\
      Hanging Mug & \textbf{65} & \textbf{56} & 16 & 12 & 21 & 33 & 18 & 17 & 38 & 38 & 51 & \secondbest{43} & \secondbest{55} & 39 \\
      Lift Pot & \textbf{100} & \textbf{100} & \secondbest{98} & 98 & \textbf{100} & \textbf{100} & 96 & 85 & 96 & \secondbest{99} & \textbf{100} & \secondbest{99} & \textbf{100} & 98 \\
      Move Can Pot & \secondbest{95} & \secondbest{92} & 76 & 78 & 93 & \textbf{93} & 51 & 55 & 34 & 74 & \textbf{98} & \textbf{93} & \textbf{98} & \textbf{93} \\
      Move Pillbottle Pad & \textbf{100} & \textbf{100} & 90 & 90 & \textbf{100} & \secondbest{99} & 84 & 61 & 93 & 96 & 97 & 90 & \secondbest{98} & 97 \\
      Move Playingcard Away & \textbf{100} & \textbf{100} & 78 & 72 & \textbf{100} & \textbf{100} & \secondbest{96} & 84 & \textbf{100} & \secondbest{96} & \textbf{100} & \textbf{100} & \textbf{100} & \textbf{100} \\
      Move Stapler Pad & 84 & 63 & 92 & 82 & 59 & 71 & 56 & 42 & 83 & \secondbest{85} & \secondbest{94} & \textbf{87} & \textbf{96} & 83 \\
      Open Laptop & \textbf{100} & \textbf{100} & \secondbest{96} & 98 & \secondbest{96} & 90 & 90 & 96 & 95 & 91 & \textbf{100} & \textbf{100} & \textbf{100} & \secondbest{99} \\
      Open Microwave & 46 & 34 & \secondbest{74} & 66 & 56 & \secondbest{80} & 34 & 77 & \textbf{95} & \textbf{91} & 41 & 43 & 66 & 64 \\
      Pick Diverse Bottles & 81 & \secondbest{88} & 82 & 70 & \secondbest{93} & 87 & 81 & 71 & 90 & \textbf{91} & 91 & \secondbest{88} & \textbf{96} & 80 \\
      Pick Dual Bottles & \textbf{100} & 94 & 86 & 86 & \textbf{100} & \textbf{100} & 93 & 63 & \secondbest{96} & 90 & \textbf{100} & \secondbest{95} & \textbf{100} & 93 \\
      Place A2B Left & 94 & 89 & 94 & 88 & 96 & \textbf{94} & 87 & 82 & 88 & 79 & \textbf{98} & \secondbest{91} & \secondbest{97} & 85 \\
      Place A2B Right & \textbf{98} & 90 & 90 & \secondbest{92} & \secondbest{91} & \textbf{94} & 87 & 84 & \secondbest{91} & 87 & 89 & \textbf{94} & \textbf{98} & 84 \\
      Place Bread Basket & 86 & \textbf{94} & 82 & 82 & \textbf{94} & \textbf{94} & 77 & 64 & 91 & \textbf{94} & 92 & 85 & \secondbest{93} & \secondbest{87} \\
      Place Bread Skillet & 92 & \textbf{94} & \secondbest{94} & 90 & \textbf{95} & 92 & 85 & 66 & 86 & 83 & 90 & 83 & 88 & \secondbest{93} \\
      Place Burger Fries & \textbf{98} & 92 & \textbf{98} & 96 & \secondbest{95} & \textbf{98} & 94 & 87 & \textbf{98} & \textbf{98} & 93 & 96 & \textbf{98} & \secondbest{97} \\
      Place Can Basket & 72 & 67 & 78 & 74 & 83 & \secondbest{80} & 62 & 62 & 81 & 76 & \textbf{92} & 65 & \secondbest{84} & \textbf{81} \\
      Place Cans Plasticbox & \secondbest{98} & \textbf{100} & \textbf{100} & \textbf{100} & \textbf{100} & 98 & 94 & 84 & \secondbest{98} & 94 & \textbf{100} & 95 & \textbf{100} & \secondbest{99} \\
      Place Container Plate & 98 & \textbf{100} & 98 & 96 & 97 & 98 & \secondbest{99} & 95 & 98 & \secondbest{99} & \textbf{100} & \textbf{100} & 96 & 96 \\
      Place Dual Shoes & 88 & \secondbest{88} & 96 & 84 & 94 & 81 & 75 & 75 & 93 & 87 & \secondbest{98} & \textbf{94} & \textbf{100} & \textbf{94} \\
      Place Empty Cup & \textbf{100} & \textbf{100} & 90 & 90 & \textbf{100} & \textbf{100} & \textbf{100} & \secondbest{99} & \secondbest{99} & 98 & \secondbest{99} & \textbf{100} & \textbf{100} & \textbf{100} \\
      Place Fan & \textbf{100} & \textbf{96} & 92 & 94 & 95 & 88 & 87 & 85 & 91 & 87 & 92 & 93 & \secondbest{99} & \secondbest{95} \\
      Place Mouse Pad & 84 & 89 & 88 & \secondbest{90} & \secondbest{92} & \textbf{93} & 60 & 39 & 66 & 68 & 91 & 84 & \textbf{95} & 86 \\
      Place Object Basket & 82 & \secondbest{90} & \secondbest{90} & \textbf{92} & 89 & 85 & 80 & 76 & 81 & 87 & \textbf{92} & \secondbest{90} & 89 & \secondbest{90} \\
      Place Object Scale & 83 & \secondbest{88} & 88 & 80 & \textbf{98} & 87 & 86 & 80 & 88 & 85 & 95 & \secondbest{88} & \secondbest{96} & \textbf{91} \\
      Place Object Stand & 88 & 91 & \textbf{100} & \textbf{98} & \secondbest{99} & 91 & 91 & 85 & 98 & \secondbest{97} & 92 & 93 & \secondbest{99} & 96 \\
      Place Phone Stand & \textbf{98} & \textbf{98} & 82 & 72 & \textbf{98} & \secondbest{97} & 81 & 81 & 87 & 86 & 93 & 94 & \secondbest{96} & \secondbest{97} \\
      Place Shoe & 97 & \secondbest{98} & 98 & 96 & \secondbest{99} & 97 & 92 & 93 & \secondbest{99} & 97 & \textbf{100} & \textbf{100} & \secondbest{99} & \textbf{100} \\
      Press Stapler & \textbf{98} & \textbf{100} & \secondbest{96} & 96 & 82 & 88 & 87 & 83 & 93 & \secondbest{98} & \textbf{98} & 97 & \secondbest{96} & \textbf{100} \\
      Put Bottles Dustbin & \secondbest{93} & 82 & 72 & 70 & 82 & \secondbest{87} & 84 & 79 & 81 & 79 & \textbf{94} & \textbf{92} & 89 & 85 \\
      Put Object Cabinet & \textbf{94} & \secondbest{82} & 74 & 74 & 87 & 80 & 80 & 79 & 88 & 71 & \secondbest{90} & \secondbest{82} & 89 & \textbf{84} \\
      Rotate QRcode & \secondbest{95} & 94 & 90 & 84 & 92 & \secondbest{95} & 89 & 87 & 89 & 73 & 94 & 89 & \textbf{96} & \textbf{98} \\
      Scan Object & \textbf{96} & 86 & 60 & 64 & 90 & 89 & 72 & 65 & 67 & 66 & \textbf{96} & \secondbest{90} & \secondbest{95} & \textbf{96} \\
      Shake Bottle & \textbf{100} & \textbf{100} & \textbf{100} & \textbf{100} & \textbf{100} & \secondbest{98} & \secondbest{99} & 97 & \textbf{100} & 97 & \textbf{100} & \textbf{100} & \textbf{100} & \textbf{100} \\
      Shake Bottle Horizontally & \textbf{100} & \textbf{100} & \textbf{100} & 98 & \secondbest{99} & \secondbest{99} & \secondbest{99} & \secondbest{99} & \textbf{100} & 98 & \textbf{100} & \textbf{100} & \textbf{100} & \textbf{100} \\
      Stack Blocks Three & \secondbest{98} & \secondbest{96} & 70 & 78 & \textbf{100} & \textbf{99} & 91 & 76 & 91 & 95 & 90 & 75 & 89 & 91 \\
      Stack Blocks Two & \textbf{100} & \textbf{100} & \textbf{100} & 94 & \textbf{100} & \secondbest{99} & 97 & \textbf{100} & \textbf{100} & 98 & \textbf{100} & 97 & \secondbest{99} & \secondbest{99} \\
      Stack Bowls Three & 77 & \secondbest{86} & 70 & 72 & \secondbest{89} & 79 & 77 & 71 & 79 & \textbf{87} & \textbf{90} & 80 & 83 & 77 \\
      Stack Bowls Two & 90 & 96 & 96 & 92 & \secondbest{98} & \textbf{99} & 95 & 96 & \secondbest{98} & \secondbest{98} & \textbf{100} & \textbf{99} & 97 & 96 \\
      Stamp Seal & 78 & 86 & \secondbest{96} & \textbf{98} & \textbf{98} & \secondbest{95} & 79 & 55 & 93 & 92 & 89 & 88 & 91 & 87 \\
      Turn Switch & 66 & 56 & \secondbest{82} & \textbf{84} & 54 & 57 & 62 & 54 & \textbf{84} & \secondbest{78} & 47 & 56 & 59 & 53 \\
      \midrule
      \textbf{Average}
        & 91.98 & \secondbest{90.52}
        & 86.36 & 85.04
        & 91.50 & \textbf{90.92}
        & 82.74 & 76.76
        & 88.66 & 87.02
        & \secondbest{92.64} & 89.80
        & \textbf{93.86} & \textbf{90.92} \\
      \bottomrule
    \end{tabular}%
  }
\end{table*}

\Needspace{3\baselineskip}
Across all 50 tasks, CLEAR ranks first or tied for first on 22/50 clean
and 17/50 randomized tasks (top-two on 37/50 and 30/50, respectively),
reaching at least 90\% success on 39/50 clean and 35/50 randomized tasks
while outperforming or matching LaWAM on 34/50 clean (22 wins, 12 ties)
and 33/50 randomized tasks (20 wins, 13 ties).

The largest gains over LaWAM occur on articulated, multi-step, and
contact-rich manipulation tasks---such as Open Microwave (+25/+21 pp),
Stack Blocks Three (+16 pp randomized), Place Can Basket (+16 pp
randomized), and Turn Switch (+12 pp clean)---whereas the lowest absolute
rates across methods remain on tight-clearance or precision-grasp tasks
such as Hanging Mug and Turn Switch.

\FloatBarrier
\section{CLEAR Training Pipeline}
\label{sec:clear-training-pipeline}

We first prepare frozen representation teachers, then apply world alignment
(W), action-latent predictor learning (P), and joint optimization (E) on
both LIBERO and RoboTwin. P denotes the plan-learning phase; it trains
the action-latent predictor rather than a separate plan representation.
Table~\ref{tab:clear-finetuning-schedules} reports per-phase optimizer
updates after gradient accumulation, excluding initialization checkpoints
and teacher training.

\begin{table*}[!htbp]
    \centering
    \small
    \setlength{\tabcolsep}{4pt}
    \begin{tabular*}{\textwidth}{@{\extracolsep{\fill}}llrrrrr@{}}
        \toprule
        Platform & Phase & Updates & Warmup & Batch & VLM LR & Other LR \\
        \midrule
        LIBERO & W & 2,000 & 120 & 256 & Frozen & $10^{-4}$ \\
               & P & 8,000 & 480 & 256 & $10^{-5}$ & $10^{-4}$ \\
               & E & 15,000 & 900 & 256 & $10^{-5}$ & $10^{-4}$ \\
        \midrule
        RoboTwin & W & 8,000 & 480 & 1,024 & Frozen & $10^{-4}$ \\
                 & P & 12,000 & 720 & 1,024 & $5\!\times\!10^{-5}$ & $10^{-4}$ \\
                 & E & 30,000 & 1,800 & 1,024 & $10^{-4}$ & $10^{-4}$ \\
        \bottomrule
    \end{tabular*}
    \caption{\textbf{Platform-specific policy finetuning schedules.}
    Batch denotes global batch size. Learning rates are peak values and
    apply only to trainable parameters; ``Other LR'' covers the active
    prediction heads, world decoder, residual adapter, and action expert.
    Phase freezing is described below.}
    \label{tab:clear-finetuning-schedules}
\end{table*}

\subsection{Representation Preparation}
\label{sec:clear-teacher-preparation}

\paragraph{Effect teacher.}
For LIBERO, we initialize from the released LaWAM latent model and learn
the geometry-regularized effect representation for 40 epochs on 1.2-second
windows. DINOv3 remains frozen. The effective batch size is 512
($2$ GPUs $\times64$ samples $\times4$ accumulation steps).
AdamW uses learning rates of $3\times10^{-5}$ for the inverse-dynamics,
variational, and state-prediction modules and $10^{-5}$ for the world decoder,
with weight decay $10^{-2}$. A one-epoch learning-rate warmup precedes cosine
decay to 10\% of the peak rates. The Gaussian-prior weight is $10^{-5}$.
The neighborhood weight is zero for the first epoch and increases linearly
to 0.05 over the next four epochs. We select the epoch-39 effect checkpoint. 

For RoboTwin, we train a geometry-regularized effect teacher with the
same base architecture and effect-learning objective, including
$\mathcal{L}_{\mathrm{nbr}}$. The frozen posterior means of this trained
teacher provide the RoboTwin policy's effect-distillation targets.
We train for 40 epochs with BF16 mixed precision and an effective batch
size of 512 (two GPUs, 64 samples per GPU, and four accumulation steps).
AdamW uses learning rates of $3\times10^{-5}$ for the effect encoder,
variational head, and state decoder, and $10^{-5}$ for the world decoder,
with $(\beta_1,\beta_2)=(0.9,0.95)$ and weight decay $10^{-2}$.
The prior-KL weight is $10^{-5}$. The neighborhood weight is zero for
the first epoch and increases linearly to 0.05 over the next four epochs.
A one-epoch learning-rate warmup precedes cosine decay to 10\% of the
peak rates. We select the epoch-9 checkpoint using validation
reconstruction and geometry criteria without consulting the test split.

For LIBERO (\texttt{agentview\_rgb}) and RoboTwin, respectively, \(d_r=2048/8192\) and \(\gamma\approx0.140903/0.156813\). The latent bank is refreshed at epochs \(5,10,\ldots,35\).
\paragraph{Effect-teacher temporal window.}

 On LIBERO, both Stage-1 teachers are trained on 1.2 s windows (24 steps, 20 Hz) and reused frozen on 0.4 s Stage-2 windows (8 steps, 20 Hz) by encoding $(F_t, F_{t+0.4\text{s}})$ and interpolating the 8 incremental commands into 24 ActionVAE slots (Appendix~\ref{sec:clear-libero-schedule}).

\paragraph{Trajectory teacher.}
The conditional TCN uses hidden and condition widths of 128, kernel size
3, and dilations $(1,2,4,8)$. We initialize the ActionVAE from a deterministic
conditional autoencoder trained with learning rate $3\times10^{-4}$ and
weight decay $10^{-4}$, with budgets of 100 epochs on LIBERO and 50,000
updates on RoboTwin. The subsequent variational training budget is 10,000
updates, using AdamW at $10^{-4}$ with weight decay $10^{-4}$.
The latent prior is standard normal. LIBERO ramps the KL weight to 0.2 over
200 updates without a mean-only warmup; RoboTwin uses 500 mean-only updates
followed by a 2,500-update ramp to $10^{-3}$.
Both use 0.02 nats of free bits per latent dimension and log-variance bounds
$[-6,2]$. Reconstruction uses separately masked SmoothL1 losses
(threshold 0.1) for position, rotation-vector coordinates, and gripper width,
weighted $1:1:0.5$. The selected variational teachers are LIBERO step 9,889
and RoboTwin step 5,000; these selections are distinct from their training
budgets.

\paragraph{Offline target construction.}
After freezing the teachers, we cache the effect mean and the
action posterior mean and log-variance for each training window. A fixed
affine normalization maps latent targets into policy coordinates; action
variances are transformed along with their means. Codes are restored to
native coordinates before entering the world or trajectory decoder.
The frozen ActionVAE decoder remains available during policy training for
trajectory supervision, but is not the deployed action generator.

\subsection{Policy Objectives and Phase Roles}
\label{sec:clear-phase-objectives}

Let $\mathcal{L}_e$ supervise the prediction using the frozen,
geometry-regularized effect teacher on both benchmarks. LIBERO uses
SmoothL1 with threshold 0.1 on normalized teacher means; RoboTwin uses
MSE between $\widehat z_e$ and $z_e^\star$ in the trained teacher's native
coordinates ($\mathcal{N}_e$ is the identity). The future-feature loss
$\mathcal{L}_f$ is MSE. The action-representation objective in Eq.~\eqref{eq:clear-policy-objective} is
\begin{equation}
\begin{gathered}
\mathcal{L}_a=\frac{1}{32}\mathbb{E}\bigl[D_{\mathrm{KL}}(q_a^\star\,\|\,p_\theta^a)\bigr]+0.5\mathcal{L}_{\mu}+0.2\mathcal{L}_{\mathrm{traj}},\\
\mathcal{L}_{\mu}=\operatorname{SmoothL1}_{0.1}(\widehat\mu_a,\mu_a^\star).
\end{gathered}
\label{eq:clear-training-plan-loss}
\end{equation}
Here both Gaussians use the same normalized coordinates, and the KL is
averaged over the batch and latent dimensions. $\mathcal{L}_{\mathrm{traj}}$
reconstructs the demonstrated trajectory through the frozen ActionVAE
decoder using the predicted action mean, current state, and detached
predicted effect. Its position, rotation, and gripper terms use
the same $1:1:0.5$ weighting. Although the decoder weights are frozen,
gradients propagate through it to the predicted action latent.

\begin{table}[!htbp]
\centering
\begin{minipage}{\originalcolumnwidth}
    \centering
    \small
    \begin{tabular}{@{}lrrrr@{}}
        \toprule
        Phase & $\mathcal{L}_{\mathrm{FM}}$ & $\mathcal{L}_e$
              & $\mathcal{L}_a$ & $\mathcal{L}_f$ \\
        \midrule
        W & 0 & 1 & 0 & 1 \\
        P & 1 & 0.1 & 0.5 & 0.1 \\
        E  & 1 & 0.1 & 0.25 & 0.1 \\
        \bottomrule
    \end{tabular}
    \caption{\textbf{Weights in the policy training objective.}
    Each row defines the weighted sum of the four losses. The definition of
    $\mathcal{L}_e$ follows the platform's effect teacher.
    The action-distillation weights multiply the complete objective in
    Eq.~\eqref{eq:clear-training-plan-loss}.}
    \label{tab:clear-phase-loss-weights}
\end{minipage}
\end{table}

In W, only the effect prediction head and world decoder are updated; the
VLM, action predictor, and action expert are frozen. In P, the VLM,
effect predictor, action predictor, and residual adapter are
trainable, while the world decoder and action-expert weights remain frozen.
The frozen expert can still transmit flow-loss gradients to its trainable
inputs. E additionally updates the world decoder and action expert.
DINOv3, posterior teachers, and the trajectory decoder remain frozen in all
policy phases. The action predictor receives detached visual features and effect codes;
its losses therefore do not backpropagate through these inputs to the
visual prediction path. The effect and future-feature objectives directly
supervise that path.

\subsection{LIBERO Finetuning}
\label{sec:clear-libero-schedule}

Starting from the released pretrained LaWAM model, we first run 25,000
updates under the baseline SFT schedule. We then train CLEAR for 2,000 W updates, 8,000 P updates, and 15,000 E
updates, totaling 25,000 additional policy updates.

P and E start from the preceding phase's monitoring-loss-selected
checkpoint, each with a fresh optimizer and learning-rate schedule.
Four GPUs, per-device batch 16, and four accumulation steps give global
batch 256. The policy retains the first 16 language blocks; the VLM is
frozen in W and its configured trainable modules are updated in P and E.

During P, action-latent residual conditioning is disabled for the first
6,000 updates. Over updates 6,000--6,999, the probability of conditioning
on a teacher action latent decreases linearly from 0.5 to zero, and the
predicted residual input is detached from the action predictor. From
update 7,000 onward, predicted codes drive the residual and receive
flow-loss gradients. E uses predicted codes throughout, with 0.1
residual-conditioning dropout during training. Eight physical control
intervals at 20\,Hz define each 0.4-second policy chunk; the frozen
ActionVAE interface resamples these into 24 trajectory slots without
changing the physical duration.

\subsection{RoboTwin Finetuning}
\label{sec:clear-robotwin-schedule}

Starting from the released pretrained LaWAM model, we train CLEAR for 8,000 W updates, 12,000 P
updates and 30,000 E updates, totaling 50,000 additional policy updates. The effect mapping, dense
action predictor, and zero-initialized residual are optimized in P,
followed by joint policy optimization in E. Eight H200 GPUs, per-device
batch 32, and four accumulation steps give global batch 1,024.
Training uses dense stride-one windows from the merged RoboTwin data,
with 36 physical actions at 30\,Hz per 1.2-second chunk.

The residual curriculum uses global Stage~2 update counts, including W.
Conditioning is disabled throughout W and the first 4,000 P updates.
The teacher-conditioning probability decreases from 0.5 to zero over
global updates 12,000--13,999 (P-local updates 4,000--5,999), and flow
gradients enter the action predictor from global update 14,000
(P-local update 6,000). E uses predicted action latents with 0.1 conditioning
dropout. The VLM is frozen in W, with peak learning rate $5\times10^{-5}$
in P and $10^{-4}$ in E. The world decoder is trained in W, frozen in P,
and unfrozen in E; the action expert remains frozen through W/P and is
unfrozen in E.

\subsection{Optimization and Checkpoint Selection}
\label{sec:clear-training-selection}

All policies use BF16 mixed precision, AdamW with
$(\beta_1,\beta_2)=(0.9,0.95)$ and $\epsilon=10^{-8}$, and gradient-norm
clipping at 1.0. LIBERO and RoboTwin use weight decay $10^{-8}$ and
phase-wise cosine schedules following the warmups in
Table~\ref{tab:clear-finetuning-schedules}. Their learning-rate multiplier
decays to 0.005 of each group's peak rate, corresponding to
$5\times10^{-7}$ for a group peaking at $10^{-4}$.

Simulation phases evaluate the total training objective every 500 updates
over 20 monitoring batches and select the lowest-loss checkpoint for the
next phase. LIBERO follows the inherited all-row training convention:
its tail monitoring subset is not an independent unseen validation
set. RoboTwin uses episode-disjoint training and validation splits.

\clearpage
\section{Additional Experiments and Analysis Details}
\label{sec:representation-analysis-details}

\begin{figure}[!htbp]
    \centering
    \includegraphics[width=1.0\textwidth]{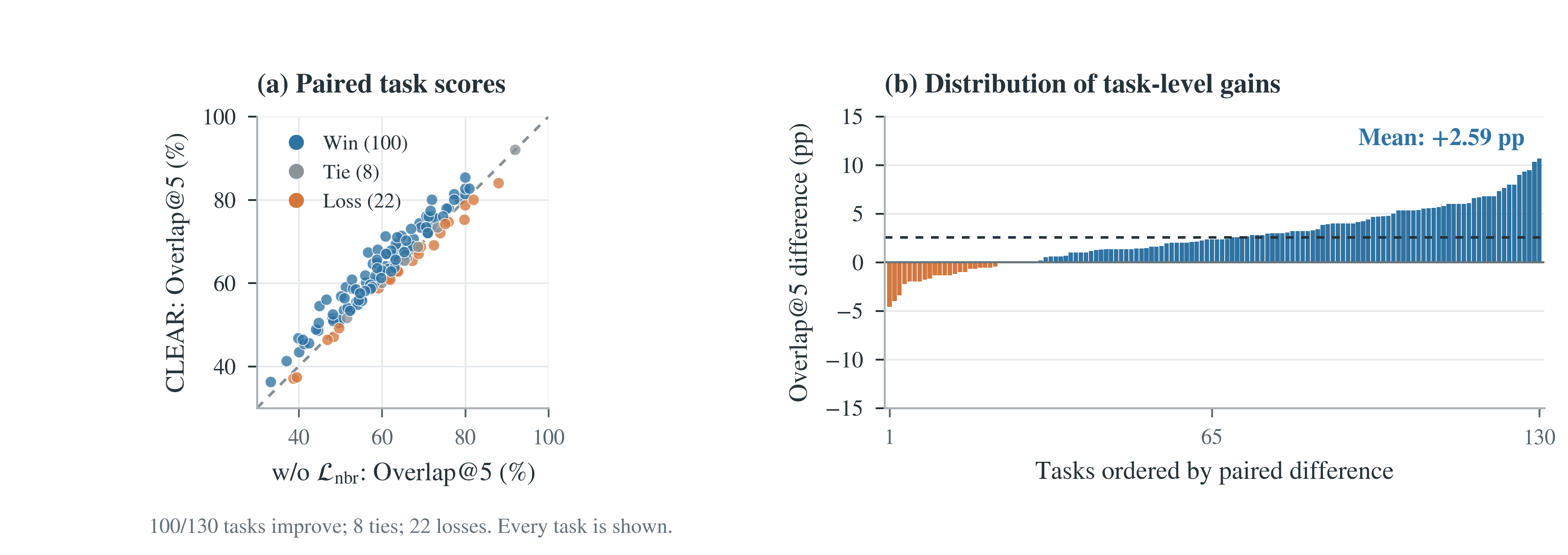}
    \caption{\textbf{Task-level consistency of neighborhood preservation.}
    (a) Paired within-task Overlap@5 comparing CLEAR against w/o $\mathcal{L}_{\mathrm{nbr}}$
    across all 130 tasks on 650 unseen LIBERO episodes;
    the diagonal indicates equal scores.
    (b) Task-level differences (CLEAR minus w/o $\mathcal{L}_{\mathrm{nbr}}$), sorted by value, with the dashed
    line marking the mean improvement of 2.59 percentage points.
    Manifold regularization improves neighborhood overlap
    on 100 of 130 tasks.}
    \label{fig:effect_task_consistency}
\end{figure}

\subsection{Effect Neighborhood Evaluation}
\label{sec:effect-neighborhood-evaluation}

We evaluate 2,975 non-overlapping transitions from 650 unseen LIBERO
episodes across 130 tasks. This representation-analysis pool is distinct
from the 40-task policy evaluation described in
Section~\ref{sec:experimental-setup}. The full effect encoder is compared with a
matched-budget counterpart trained without the neighborhood loss
$\mathcal{L}_{\mathrm{nbr}}$.
Let $\mathcal{N}^{v}_{k}(i)$ and $\mathcal{N}^{e}_{k}(i)$ denote the $k$
nearest neighbors of transition $i$, excluding $i$ itself, under frozen DINOv3 visual-transition
descriptors and effect posterior means, respectively. Neighborhood
preservation is measured by
\begin{equation}
    \mathrm{Overlap}@k(i)
    =\frac{\left|\mathcal{N}^{v}_{k}(i)
        \cap\mathcal{N}^{e}_{k}(i)\right|}{k}.
    \label{eq:neighborhood_overlap}
\end{equation}
We average scores within episodes, then within tasks, and finally across
tasks with equal task weights.

Table~\ref{tab:effect_neighborhoods} reports within-task, global, and
context-matched neighborhoods. The context-matched evaluation restricts
candidates to the 64 transitions with the most similar initial DINOv3
visual contexts. We also report within-task local Spearman distance-rank
correlation, $\rho_{\mathrm{local}}$.
Figure~\ref{fig:effect_task_consistency} shows the per-task within-task
Overlap@5 comparison: regularization improves 100 of 130 tasks, with a
mean gain of 2.59 percentage points.

\subsection{Execution-Residual and Endpoint-Effect Probes}
\label{sec:execution-probe-details}

\begin{table*}[!htbp]
\centering\small
\setlength{\tabcolsep}{5pt}
\begin{tabular*}{\textwidth}{@{\extracolsep{\fill}}llcccc@{}}
\toprule
& & \multicolumn{2}{c}{\textbf{Execution Residual (50D)}} & \multicolumn{2}{c}{\textbf{Endpoint Visual Effect}} \\
\cmidrule(lr){3-4}\cmidrule(lr){5-6}
Probe & Input & Teacher & Predicted & Teacher & Predicted \\
\midrule
\multicolumn{6}{@{}l}{\textit{(a) In-Distribution Stage-2 Split (1,941 windows, 16 episodes; main-paper protocol in Sec.~\ref{sec:representation_analysis})}} \\
\midrule
Ridge & $\mathbf{s}$ & 0.0356 & 0.0356 & 0.0093 & 0.0093 \\
& $[\mathbf{s};\mathbf{z}_e]$ & 0.1614 & 0.1649 & 0.4263 & 0.2687 \\
& $[\mathbf{s};\mathbf{z}_{\mathrm{LaWAM}}]$ & 0.1597 & 0.1769 & \textbf{0.7911} & \textbf{0.4662} \\
& $[\mathbf{s};\mathbf{z}_a]$ & \textbf{0.5570} & \textbf{0.3417} & 0.0884 & 0.0906 \\
\addlinespace[2pt]
MLP & $\mathbf{s}$ & $0.0699\pm0.0018$ & $0.0699\pm0.0018$ & $0.0183\pm0.0033$ & $0.0183\pm0.0033$ \\
& $[\mathbf{s};\mathbf{z}_e]$ & $0.2611\pm0.0026$ & $0.2641\pm0.0017$ & $0.7562\pm0.0108$ & $0.5187\pm0.0235$ \\
& $[\mathbf{s};\mathbf{z}_{\mathrm{LaWAM}}]$ & $0.2910\pm0.0014$ & $0.3017\pm0.0020$ & $\mathbf{0.8712}\pm0.0016$ & $\mathbf{0.6380}\pm0.0113$ \\
& $[\mathbf{s};\mathbf{z}_a]$ & $\mathbf{0.7183}\pm0.0031$ & $\mathbf{0.4275}\pm0.0029$ & $0.2951\pm0.0224$ & $0.2198\pm0.0153$ \\
\midrule
\multicolumn{6}{@{}l}{\textit{(b) Unseen Closed-Loop Trajectories (2,636 windows, 32 unseen episodes across 8 tasks; 4-fold episode-disjoint CV)}} \\
\midrule
Ridge & $\mathbf{s}$ & 0.0032 & 0.0032 & 0.2616 & 0.2616 \\
& $[\mathbf{s};\mathbf{z}_e]$ & 0.0737 & 0.0819 & 0.8698 & 0.7175 \\
& $[\mathbf{s};\mathbf{z}_{\mathrm{LaWAM}}]$ & 0.0169 & 0.0750 & \textbf{0.9410} & \textbf{0.7428} \\
& $[\mathbf{s};\mathbf{z}_a]$ & \textbf{0.3487} & \textbf{0.2125} & 0.5864 & 0.5795 \\
\addlinespace[2pt]
MLP & $\mathbf{s}$ & $0.0570\pm0.0018$ & $0.0570\pm0.0018$ & $0.3683\pm0.0053$ & $0.3683\pm0.0053$ \\
& $[\mathbf{s};\mathbf{z}_e]$ & $0.2138\pm0.0077$ & $0.2217\pm0.0030$ & $0.9239\pm0.0018$ & $0.7424\pm0.0112$ \\
& $[\mathbf{s};\mathbf{z}_{\mathrm{LaWAM}}]$ & $0.2548\pm0.0043$ & $0.2764\pm0.0073$ & $\mathbf{0.9533}\pm0.0035$ & $\mathbf{0.7603}\pm0.0109$ \\
& $[\mathbf{s};\mathbf{z}_a]$ & $\mathbf{0.4062}\pm0.0035$ & $\mathbf{0.3118}\pm0.0085$ & $0.7327\pm0.0066$ & $0.6653\pm0.0095$ \\
\bottomrule
\end{tabular*}
\caption{\textbf{Complementary execution-residual and endpoint-effect semantic probes (task-macro $R^2$).}
Panel~(a) reports the in-distribution Stage-2 split referenced in Section~\ref{sec:representation_analysis} (1,941 windows across 16 episodes), augmented with the endpoint visual effect column using identical 46D $[\mathbf{s};\mathbf{z}]$ inputs.
Panel~(b) evaluates the same dual targets on 2,636 non-clamped 0.4-s windows from 32 completely unseen closed-loop LIBERO rollout episodes spanning eight tasks (two per suite; balanced 16 CLEAR + 16 LaWAM rollouts) via 4-fold episode-disjoint cross-validation.
Teacher latents encode observed transitions or trajectories; predicted latents are policy-generated; MLP results report mean $\pm$ sample standard deviation over three probe seeds.
Across both regimes, $[\mathbf{s};\mathbf{z}_a]$ leads on 50D intermediate execution residuals (8/8 tasks over both $\mathbf{z}_e$ and $\mathbf{z}_{\mathrm{LaWAM}}$) while scoring far below visual latents on endpoint visual scene-change magnitude (0/8 tasks above either on unseen rollouts), confirming non-redundant specialization.}
\label{tab:execution_probe}
\end{table*}

\paragraph{Targets.}
We probe two complementary targets over each 0.4-second window (eight waypoints at 20\,Hz).
First, for intermediate execution, let
$(\mathbf{p}_i,R_i,g_i)$ denote position, orientation, and gripper width,
with poses expressed in the initial end-effector frame, so that
$\mathbf{p}_0=0$ and $R_0=I$. We remove the
endpoint-interpolated motion:
\begin{equation}
\begin{gathered}
\mathbf{r}^{p}_i=\mathbf{p}_i-\tfrac{i}{8}\mathbf{p}_8,\quad\mathbf{r}^{R}_i=\operatorname{Log}(\bar R_i^\top R_i),\\
\bar R_i=\operatorname{Exp}\!\left(\tfrac{i}{8}\operatorname{Log}(R_8)\right),\quad i=1,\ldots,7.
\end{gathered}
\label{eq:execution-residual-target}
\end{equation}
Here, $\operatorname{Exp}:\mathbb{R}^3\to\mathrm{SO}(3)$ maps rotation
vectors to rotation matrices, and $\operatorname{Log}$ maps rotations back
to rotation vectors. Together with $\Delta g_i=g_i-g_0$, the execution-residual target is
$\mathbf{r}=[\mathbf{r}^{p}_{1:7};\mathbf{r}^{R}_{1:7};
\Delta g_{1:8}]\in\mathbb{R}^{50}$.

Second, to verify that $\mathbf{z}_a$ does not redundantly re-encode the endpoint scene change already represented by $\mathbf{z}_e$, we probe the scalar endpoint visual effect magnitude $\log(\epsilon + \overline{\|\mathrm{LN}(F_{t+7})-\mathrm{LN}(F_t)\|_{\mathrm{RMS}}})$ computed from frozen DINOv3 patch features across the window endpoints.

\paragraph{Inputs and fitting.}
We predict each target from matched-width $[\mathbf{s};\mathbf{z}]\in\mathbb{R}^{46}$,
combining the 14-dimensional current state with a 32-dimensional latent.
The effect and action teacher inputs are posterior means $z_e^\star$ and
$z_a^\star$; their predicted counterparts are $\widehat z_e$ and
$\widehat z_a$. The LaWAM baseline uses the corresponding posterior mean
and policy prediction. All representations are frozen, and all
state-plus-latent inputs have the same dimensionality. We fit standardized
Ridge regressors (selecting regularization $\alpha\in\{10^{-4},\ldots,10^{3}\}$ on episode-disjoint validation splits) and MSE-trained MLPs (three seeds), with a state-only probe as a baseline.

\paragraph{In-distribution and unseen-trajectory evaluation.}
Table~\ref{tab:execution_probe}(a) first reports the in-distribution Stage-2
split described in Section~\ref{sec:representation_analysis} (1,941 windows
from 16 Stage-2 training episodes across eight tasks, excluded from probe
fitting). While predicted $[\mathbf{s};\mathbf{z}_a]$ improves execution-residual
Ridge $R^2$ over $\mathbf{z}_e$ and $\mathbf{z}_{\mathrm{LaWAM}}$ by $+0.1768$
and $+0.1648$ ($0.3417$ vs.\ $0.1649$/$0.1769$; MLP $0.4275$ vs.\ $0.2641$/$0.3017$),
the ordering reverses sharply on endpoint visual effect magnitude: $[\mathbf{s};\mathbf{z}_a]$
attains only $0.0884$ (teacher) and $0.0906$ (predicted) Ridge $R^2$, compared with
$0.4263$/$0.2687$ for $\mathbf{z}_e$ and $0.7911$/$0.4662$ for $\mathbf{z}_{\mathrm{LaWAM}}$
(MLP $0.2951$/$0.2198$ vs.\ $0.7562$/$0.5187$ and $0.8712$/$0.6380$).

To test whether this double dissociation generalizes strictly outside the
training trajectories, Table~\ref{tab:execution_probe}(b) additionally evaluates
32 unseen closed-loop LIBERO rollout episodes across eight representative tasks
(two tasks per LIBERO suite, balanced with 16 CLEAR rollouts and 16 official
LaWAM rollouts to avoid single-policy bias), yielding 2,636 non-clamped
0.4-second windows never seen by the Stage-1 teachers, Stage-2 policies, or
probe heads. Evaluated strictly out-of-fold via 4-fold episode-disjoint
leave-one-episode-out cross-validation per task, predicted $[\mathbf{s};\mathbf{z}_a]$
again achieves the highest execution-residual $R^2$ ($0.2125$ vs.\ $0.0819$ for
$\mathbf{z}_e$ and $0.0750$ for $\mathbf{z}_{\mathrm{LaWAM}}$ with Ridge, winning
on all 8/8 tasks; $0.3118$ vs.\ $0.2217$/$0.2764$ with MLP), with the same
ordering holding separately on CLEAR-only ($0.1606$ vs.\ $0.0039$/$-0.0239$)
and LaWAM-only ($0.2105$ vs.\ $0.0979$/$0.1009$) rollouts. Conversely, on
endpoint visual effect magnitude, $[\mathbf{s};\mathbf{z}_a]$ remains well below
both visual latents across teacher ($0.5864$ vs.\ $0.8698$/$0.9410$ Ridge;
$0.7327$ vs.\ $0.9239$/$0.9533$ MLP) and predicted ($0.5795$ vs.\ $0.7175$/$0.7428$
Ridge, lower on all 8/8 tasks; $0.6653$ vs.\ $0.7424$/$0.7603$ MLP) latents.
Both regimes thus confirm that $\mathbf{z}_a$ encodes complementary intermediate
execution rather than duplicating endpoint scene change.

\Needspace{8\baselineskip}
\subsection{Component-Ablation Protocols and Suite Results}
\label{sec:ablation-protocols}

The interventions in Section~\ref{sec:component-ablations} test the following
design choices. Table~\ref{tab:component-suite-results} gives the policy
success rates underlying Figure~\ref{fig:libero-component-ablations},
in the same order as its five legend entries. Note that Table~\ref{tab:libero}
reports the best-performing score from multi-seed LaWAM reproduction (98.6\%),
whereas all ablation variants here are trained once under an identical fixed
protocol without multi-seed selection; accordingly, single-module ablations
(98.15\%, 98.00\%, 97.55\%) should be interpreted relative to Full CLEAR
(99.05\%) rather than directly against the multi-seed-selected Table~\ref{tab:libero}
baseline.
\begin{itemize}
    \item \textbf{Without $z_a$:} remove the action-latent
    prediction and conditioning branch, retaining effect-guided control.
    \item \textbf{Without $\mathcal{L}_{\mathrm{nbr}}$:} set the
    neighborhood-loss weight to zero during effect-representation
    learning. Retain the full effect and action branches, predictor
    architecture, and remaining training procedure for downstream CLEAR.
    \item \textbf{Without $z_e$:} remove explicit effect-latent
    guidance while retaining future-feature prediction.
    \item \textbf{Without the future branch (w/o future):} remove the
    entire future-prediction branch, including $z_e$ and the predicted
    future features used for policy conditioning. This is a branch
    ablation, not a test-time change to one predictor input.
\end{itemize}

\begin{table}[!htbp]
\centering
\begin{minipage}{\originalcolumnwidth}
    \centering\small
    \setlength{\tabcolsep}{3pt}
    \begin{tabularx}{\linewidth}{@{}>{\raggedright\arraybackslash}Xrrrrr@{}}
        \toprule
        Variant & Long & Goal & Object & Spatial & Average \\
        \midrule
        Full CLEAR & 97.6 & 98.8 & 100.0 & 99.8 & 99.05 \\
        w/o $z_a$ & 95.4 & 98.2 & 99.2 & 99.8 & 98.15 \\
        w/o $\mathcal{L}_{\mathrm{nbr}}$ & 96.0 & 96.6 & 99.8 & 99.6 & 98.00 \\
        w/o $z_e$ & 95.4 & 96.4 & 99.6 & 98.8 & 97.55 \\
        w/o future & 93.6 & 95.4 & 99.0 & 98.2 & 96.55 \\
        \bottomrule
    \end{tabularx}
    \caption{\textbf{LIBERO policy ablations by suite.}
    Values are success rates (\%); averages weight the four suites equally.
    All five rows correspond to Figure~\ref{fig:libero-component-ablations}
    and are trained once under an identical fixed protocol without the
    multi-seed selection used for reproduced LaWAM (98.6\%) in
    Table~\ref{tab:libero}.
    The full-model average of 99.05\% is reported as 99.1\% in the
    main performance table.}
    \label{tab:component-suite-results}
\end{minipage}
\end{table}

\subsection{Action Predictor and Teacher Design}
\label{sec:action-design-ablation}

The action predictor infers $z_a$ from information available at
deployment, whereas the ActionVAE learns the trajectory representation
used as its training target. Table~\ref{tab:action-design-results}
separately evaluates the predictor architecture, its conditioning inputs,
the teacher's effect conditioning, and injection into the action expert.

\begin{table}[!htbp]
\centering
\begin{minipage}{\originalcolumnwidth}
    \centering\small
    \setlength{\tabcolsep}{3pt}
    \begin{tabularx}{\linewidth}{@{}>{\raggedright\arraybackslash}Xrrrrr@{}}
        \toprule
        Variant & Long & Goal & Object & Spatial & Average \\
        \midrule
        Full CLEAR & 97.6 & 98.8 & 100.0 & 99.8 & 99.05 \\
        MLP predictor & 95.8 & 96.0 & 99.6 & 99.0 & 97.60 \\
        VAE w/o $z_e$ & 94.8 & 95.2 & 97.8 & 97.0 & 96.20 \\
        Predictor w/o $z_e$ & 96.0 & 96.4 & 99.0 & 98.2 & 97.40 \\
        Predictor w/o future & 95.4 & 95.6 & 98.4 & 97.2 & 96.65 \\
        w/o $z_a$ injection & 95.6 & 95.8 & 99.2 & 98.6 & 97.30 \\
        \bottomrule
    \end{tabularx}
    \caption{\textbf{Action predictor and teacher design on LIBERO.}
    Success rates (\%) and equal-suite averages. The VAE row removes
    effect conditioning from both teacher encoder and decoder;
    the predictor-input rows omit the specified input during Stage~2
    training and evaluation, retaining the future-prediction branch.
    The final row disables action-latent injection into the expert.}
    \label{tab:action-design-results}
\end{minipage}
\end{table}

\textbf{Predictor architecture.}
We replace cross-attention in the action-latent predictor with an MLP,
retaining the action branch, its teacher targets, supervision, and
injection into the expert. Average success decreases from 99.05\%
to 97.60\%. Goal drops from 98.8\% to 96.0\%,
and Long from 97.6\% to 95.8\%. This comparison supports the
cross-attention predictor's use of spatial transition features.

\textbf{Predictor inputs.}
We omit either the explicit $\widehat z_e$ input or predicted future
information from the action predictor during Stage~2 training and
evaluation. The future-prediction branch and the expert's future
conditioning remain present. Removing the effect input reduces average
success to 97.40\%; removing future input reduces it to 96.65\%.
These results support both conditioning sources when inferring action
representations. They concern the predictor's access to these inputs,
rather than removal of the whole future branch in
Figure~\ref{fig:libero-component-ablations}. Removing the explicit effect
input also leaves an indirect route through the predicted future features.

\textbf{ActionVAE effect conditioning.}
We remove effect conditioning from both the
Stage-1 ActionVAE encoder and decoder, retaining robot-state conditioning.
The action branch remains present, with network size and training budget
matched. Average success falls to 96.20\%, a 2.85-point decrease from
full CLEAR, with lower success on all four suites. It also falls below
the 98.15\% obtained without the action branch
(Table~\ref{tab:component-suite-results}). Thus, the gain is not explained
solely by adding a trajectory representation and auxiliary supervision:
conditioning the trajectory teacher on the effect is consequential for
downstream control. This comparison directly tests Stage~1 representation
learning, separately from removing $\widehat z_e$ at the Stage~2 predictor.

\textbf{Action-latent injection.}
Retaining action-latent supervision but disabling its residual injection
into the expert yields 97.30\% average success. This intervention changes
how the predicted latent is used by the expert; it retains the predictor
inputs and the ActionVAE conditioning.

\textbf{Teacher quality and training behavior.}
We observe that poor Stage~1 ActionVAE representations can degrade
downstream control after Stage~2 distillation. The unconditioned-teacher
result, which is worse than removing the action branch, is consistent
with this observation: an auxiliary representation need not benefit
control when its targets are poorly suited to the task. We also observe
pronounced oscillations in the distillation loss and more difficult
training when the predictor lacks effect or future conditioning.
These qualitative observations suggest two requirements for effective
distillation: useful trajectory targets and sufficient conditioning
information to predict them. The loss behavior is reported qualitatively;
Table~\ref{tab:action-design-results} quantifies downstream success.

\subsection{Action-Teacher Transfer}
\label{sec:additional-ablation-comparisons}

We reuse a frozen RoboTwin-trained ActionVAE while training the downstream
policy on LIBERO. Fixed embodiment and temporal adapters
connect the source teacher to LIBERO, retaining its source-compatible
effect conditioning. Without finetuning the ActionVAE on LIBERO, the
resulting policy achieves 96.55\% average success on the four original
LIBERO suites (Table~\ref{tab:additional-component-results}).
This evaluates reuse of the trajectory teacher with
downstream policy adaptation, rather than zero-shot deployment of a
RoboTwin policy on LIBERO.

\begin{table}[!htbp]
\centering
\begin{minipage}{\originalcolumnwidth}
    \centering\small
    \setlength{\tabcolsep}{3pt}
    \begin{tabularx}{\linewidth}{@{}>{\raggedright\arraybackslash}Xrrrrr@{}}
        \toprule
        Variant & Long & Goal & Object & Spatial & Average \\
        \midrule
        Full CLEAR & 97.6 & 98.8 & 100.0 & 99.8 & 99.05 \\
        RoboTwin ActionVAE & 94.2 & 95.6 & 98.6 & 97.8 & 96.55 \\
        \bottomrule
    \end{tabularx}
    \caption{\textbf{Action-teacher transfer to LIBERO.}
    Values are suite success rates (\%) and their average. The RoboTwin
    ActionVAE variant transfers the frozen action teacher and trains
    the downstream policy on LIBERO.}
    \label{tab:additional-component-results}
\end{minipage}
\end{table}

\Needspace{8\baselineskip}
\subsection{Learning Efficiency and Training Budget}
\label{sec:efficiency-protocol}

Figure~\ref{fig:effect-training-efficiency} evaluates full CLEAR (green),
CLEAR without $\mathcal{L}_{\mathrm{nbr}}$ (blue), and the curve labeled
``Original Baseline'' in the main-paper figure (orange), which specifically
corresponds to LaWAM's Stage-2 baseline configuration (hereafter
LaWAM (Stage~2)), after 2,500, 5,000, and 12,500 updates of a 25,000-update
Stage-2 schedule. Both CLEAR variants retain the complete effect and action
branches, policy architecture, and training procedure. The sole
intervention for the blue curve is to omit $\mathcal{L}_{\mathrm{nbr}}$
from Stage-1 effect learning. Table~\ref{tab:component-suite-results}
reports suite-level results for the same component intervention.

At these checkpoints, success is 94.8/97.4/99.8\% for full CLEAR,
88.0/93.5/97.8\% for CLEAR without $\mathcal{L}_{\mathrm{nbr}}$, and
75.0/89.4/93.6\% for LaWAM (Stage~2). CLEAR's gains over the
variant without $\mathcal{L}_{\mathrm{nbr}}$ are 6.8, 3.9, and 2.0
percentage points. With the action branch retained in both variants,
this comparison isolates the neighborhood loss and shows slower
convergence when it is removed, especially early in training.
The 80\% reduction compares 2,500 full-CLEAR policy updates
with 12,500 LaWAM (Stage~2) updates: $1-2{,}500/12{,}500=0.8$.
Representation training, target caching, and initialization costs are
excluded, so this comparison does not measure total training compute.

\paragraph{Additional LaWAM training on RoboTwin.}
To examine whether continued baseline optimization closes the performance
gap, we train LaWAM for 50,000 additional steps on RoboTwin.
Table~\ref{tab:robotwin-training-budget} compares this result with the
LaWAM baseline and CLEAR. Clean success changes from 92.64\% to
92.94\% (+0.30 percentage points), while randomized success changes
from 89.80\% to 89.72\% ($-0.08$ points). These small, mixed changes
show limited benefit from the additional training in this comparison.
CLEAR remains ahead by 0.92 and 1.20 percentage points, respectively.
The extension matches CLEAR's 50,000 additional policy updates
(Appendix~\ref{sec:clear-robotwin-schedule}); this compares update
counts, not total training compute, since CLEAR also trains
representation teachers.

\begin{table}[!htbp]
\centering
\begin{minipage}{\originalcolumnwidth}
    \centering\small
    \begin{tabular*}{\linewidth}{@{\extracolsep{\fill}}lrr@{}}
        \toprule
        Method & Clean & Randomized \\
        \midrule
        LaWAM & 92.64 & 89.80 \\
        LaWAM (+50k steps) & 92.94 & 89.72 \\
        CLEAR & \textbf{93.86} & \textbf{90.92} \\
        \bottomrule
    \end{tabular*}
    \caption{\textbf{Additional-training control on RoboTwin.}
    Success rates (\%); +50k denotes 50,000 further LaWAM training
    steps. The original LaWAM and CLEAR results are those reported in
    Table~\ref{tab:robotwin-selected}.}
    \label{tab:robotwin-training-budget}
\end{minipage}
\end{table}

\subsection{Evaluation Across Random Seeds}
\label{sec:seed-evaluation}

We assess evaluation-seed sensitivity while holding the trained
checkpoint fixed for each benchmark. The main reported evaluation is
supplemented with two further evaluation seeds, giving $n=3$ results
per benchmark or evaluation condition
(Table~\ref{tab:seed-evaluation}). LIBERO scores average the four task
suites; RoboTwin scores average all 50 tasks separately under clean
and randomized conditions. For LIBERO, we use the unrounded 99.05\%
underlying the 99.1\% entry in Table~\ref{tab:libero}.

\begin{table}[!htbp]
\centering
\begin{minipage}{\originalcolumnwidth}
    \centering\small
    \begin{tabular*}{\linewidth}{@{\extracolsep{\fill}}lrrr@{}}
        \toprule
        Benchmark & Main & Add. A & Add. B \\
        \midrule
        LIBERO & 99.05 & 99.00 & 99.05 \\
        RoboTwin Clean & 93.86 & 93.66 & 93.90 \\
        RoboTwin Randomized & 90.92 & 90.64 & 91.02 \\
        \midrule
        Benchmark & \multicolumn{2}{c}{Mean $\pm$ SD (\%)} & $s^2$ (pp$^2$) \\
        \midrule
        LIBERO & \multicolumn{2}{c}{$99.03 \pm 0.03$} & 0.000833 \\
        RoboTwin Clean & \multicolumn{2}{c}{$93.81 \pm 0.13$} & 0.016533 \\
        RoboTwin Randomized & \multicolumn{2}{c}{$90.86 \pm 0.20$} & 0.038800 \\
        \bottomrule
    \end{tabular*}
    \caption{\textbf{CLEAR success rates across three evaluation seeds.}
    Top: main result and two additional evaluation seeds (\%).
    Bottom: mean $\pm$ sample standard deviation and sample variance,
    using $n-1$ with $n=3$. Checkpoints are fixed; only evaluation seeds
    change. LIBERO averages its four suites.}
    \label{tab:seed-evaluation}
\end{minipage}
\end{table}

Let $x_i$ be the aggregate success rate, expressed as a percentage,
for evaluation seed $i$. We compute
\begin{equation}
    \bar{x}=\frac{1}{n}\sum_{i=1}^{n}x_i,\qquad
    s^2=\frac{1}{n-1}\sum_{i=1}^{n}(x_i-\bar{x})^2.
    \label{eq:seed-evaluation-statistics}
\end{equation}
The reported $\pm$ term is the sample standard deviation $s=\sqrt{s^2}$,
in percentage points. Sample variance $s^2$ is reported separately
in squared percentage points. Each evaluation seed receives equal
weight; statistics are computed from the individual rates before rounding.

Mean success is $99.03\pm0.03$\% on LIBERO,
$93.81\pm0.13$\% on RoboTwin Clean, and $90.86\pm0.20$\%
on RoboTwin Randomized. We report these as descriptive variability
estimates over three evaluation seeds.
These statistics characterize repeated evaluation of fixed checkpoints;
they do not quantify variation from retraining with different seeds.

\FloatBarrier
\section{Real-World Experimental Details}
\label{sec:real-world-details}

\subsection{Robot Platform and Tasks}
\label{sec:real-world-platform}
\label{sec:real-world-tasks}

\begin{figure}[!htbp]
    \centering
    \captionsetup{width=\originalcolumnwidth}
    \includegraphics[width=0.64\originalcolumnwidth]{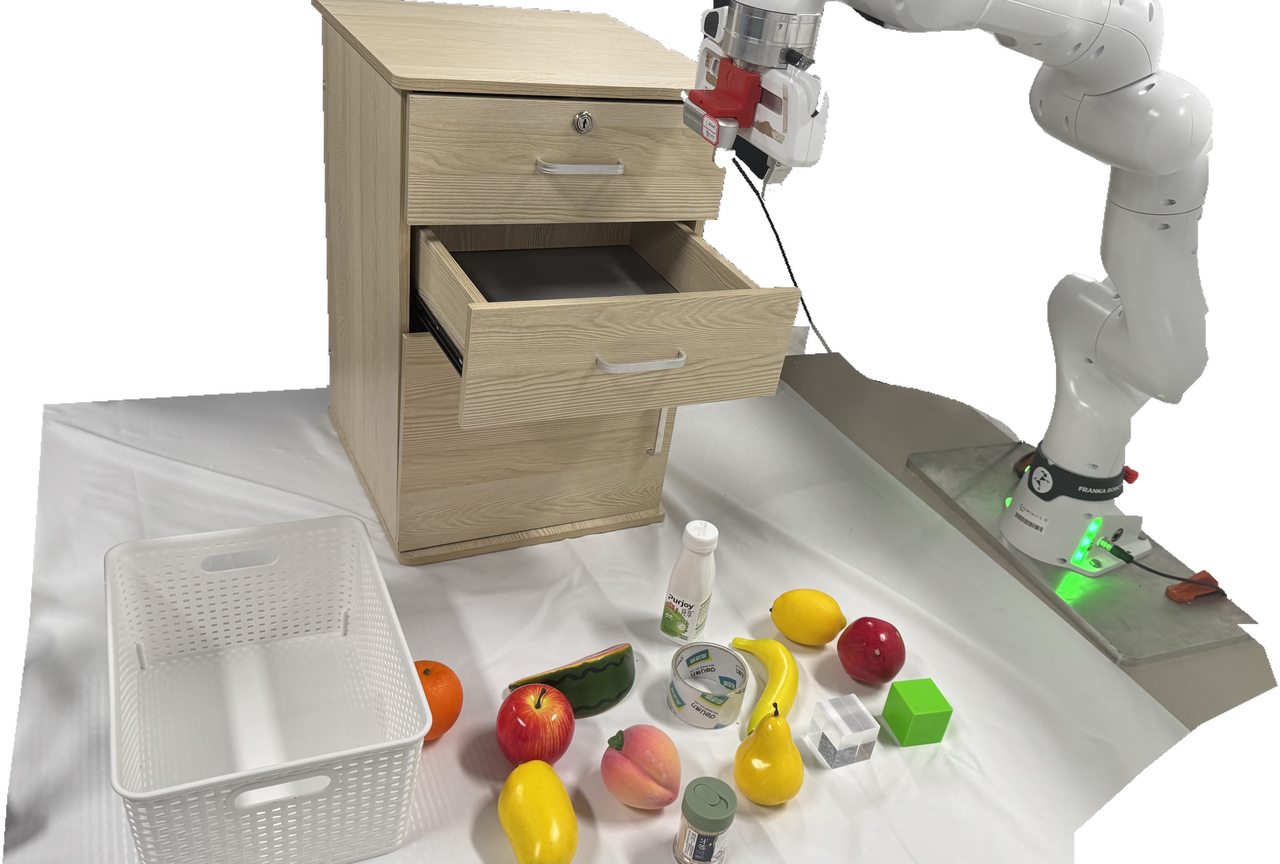}
    \caption{\textbf{Real-world experimental setup.}
    Franka arm, storage cabinet, basket, and task objects.}
    \label{fig:real-world-setup}
\end{figure}

\begin{figure}[!htbp]
    \centering
    \captionsetup{width=\originalcolumnwidth}
    \includegraphics[width=0.78\originalcolumnwidth]{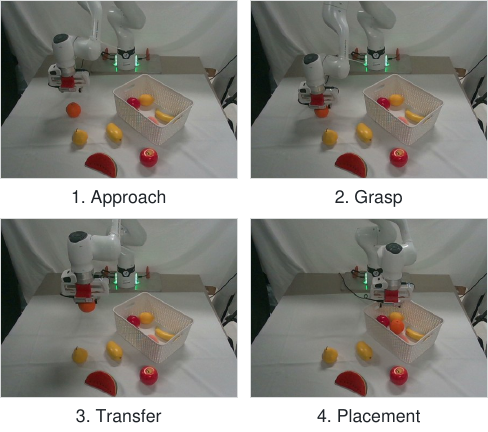}
    \caption{\textbf{Orange-to-basket task.}
    Approach, grasp, transport, and placement; read left to right, then top to bottom.}
    \label{fig:real-orange-multiview}
\end{figure}

\begin{figure}[!htbp]
    \centering
    \captionsetup{width=\originalcolumnwidth}
    \includegraphics[width=0.78\originalcolumnwidth]{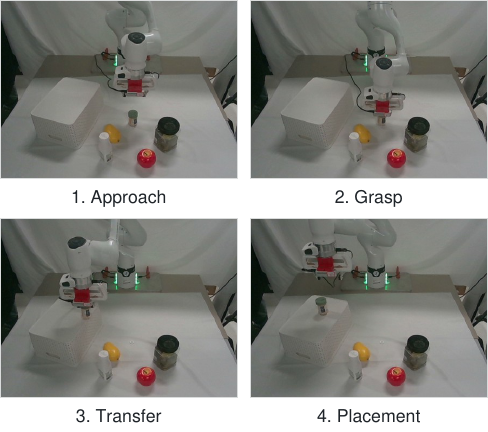}
    \caption{\textbf{Toothpick-box task.}
    Approach, grasp, transport, and placement; frame order follows Figure~\ref{fig:real-orange-multiview}.}
    \label{fig:real-toothpick-multiview}
\end{figure}

\begin{figure}[!htbp]
    \centering
    \captionsetup{width=\originalcolumnwidth}
    \includegraphics[width=0.78\originalcolumnwidth]{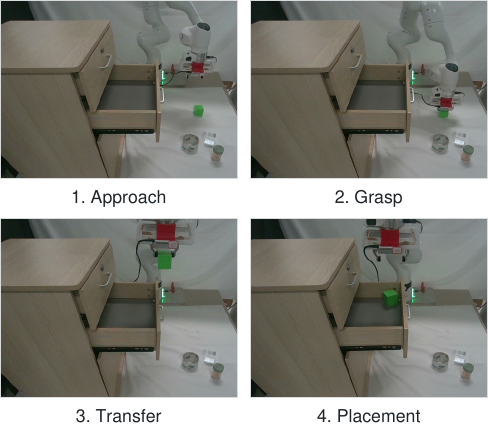}
    \caption{\textbf{Green-block task.}
    Approach, grasp, transport, and placement; frame order follows Figure~\ref{fig:real-orange-multiview}.}
    \label{fig:real-block-multiview}
\end{figure}

The platform uses a single-arm Franka manipulator with a parallel-jaw
gripper, two external Intel RealSense D455 RGB cameras, and a
wrist-mounted Intel RealSense D435i RGB camera. Policies receive only
the main external view and the wrist view, matching LIBERO's two-view
input structure; the side external camera is not a policy input.
Camera streams are configured at $640\times480$ and 30 frames per second.
The action data and deployed controller both operate at 20\,Hz
(50\,ms per command interval), matching LIBERO's action sampling rate.
Figure~\ref{fig:real-world-setup} shows the tabletop workspace, which
contains a storage cabinet, a basket, and the task objects.
We evaluate the following three tasks in the order used in
Figure~\ref{fig:real-world-recordings}.
Figures~\ref{fig:real-orange-multiview}--\ref{fig:real-block-multiview}
show their manipulation stages in the same order.

\Needspace{12\baselineskip}

\paragraph{Orange to basket.}
The robot must grasp the orange from the tabletop, transport it to the
basket, and release it inside to succeed.

\paragraph{Toothpick box to platform.}
The robot must grasp the cylindrical toothpick box and place it on the
raised platform. Success requires releasing it onto the platform.

\FloatBarrier
\Needspace{6\baselineskip}
\paragraph{Green block to drawer.}
The robot must grasp the green block and place it inside an initially
open drawer. Success requires releasing the block inside; opening the
drawer is not part of the task. Its large extent creates a contact-sensitive
placement region: the arm can inadvertently push the drawer closed
during manipulation, obstructing the target region.

\subsection{Demonstrations with Diverse Trajectories}
\label{sec:real-world-data}

We collect 30 successful demonstrations for each task, for 90
demonstrations in total. During collection, we deliberately vary the
arm's intermediate path while preserving successful task completion.
For example, the arm may take a detour or approach the target from
different directions before grasping. Thus, reaching the same task
outcome does not specify a unique execution trajectory.

This design tests control under diverse successful behaviors: the
intended scene change leaves intermediate motion choices ambiguous.
CLEAR's trajectory-supervised action latent provides a target for
action-trajectory information beyond that scene change.

\subsection{Training, Deployment, and Metrics}
\label{sec:real-world-evaluation}

We compare $\pi_{0.5}$~\citep{pi05_2025}, LaWAM~\citep{lawam_2026}, and
CLEAR. All three policies use the same 30 demonstrations per task and
are finetuned for 30k steps per task, with a batch size of 32.
$\pi_{0.5}$ is initialized from its base model checkpoint; LaWAM and
CLEAR are initialized from their respective LIBERO policy checkpoints.
The remaining optimization
settings, including learning rates, follow each method's LIBERO
configuration; CLEAR's settings are described in
Appendix~\ref{sec:clear-libero-schedule} and
Appendix~\ref{sec:clear-training-pipeline}.
CLEAR trains both its Stage-1 effect and action teachers on the
real-world demonstrations. The resulting teachers are then frozen to
provide supervision during Stage~2 policy finetuning.
CLEAR's prediction horizon follows LIBERO: each chunk contains eight
actions, spanning 0.4\,s at 20\,Hz. The policy uses the main external
and wrist images with the existing LIBERO observation preprocessing.
Robot-state processing, action parameterization, chunk execution, and
replanning follow the respective LIBERO configurations. The shared
20\,Hz rate preserves the physical duration of the action chunks.
CLEAR uses ten flow integration steps
per predicted chunk (Appendix~\ref{sec:clear-implementation}).
All methods use the same initial scene settings for evaluation.
We evaluate each method in 30 autonomous trials per task,
giving 90 trials per method and 270 trials overall. All tasks use a
200\,s timeout and a 20\,Hz control frequency. A trial that does not
complete the specified placement within 200\,s is counted as a failure.

For a method and task, let $y_i\in\{0,1\}$ indicate success in trial
$i$, $t_i$ denote its execution time, and $S=\sum_{i=1}^{30}y_i$.
We report
\begin{equation}
    \mathrm{SR}=\frac{100S}{30}\%,\qquad
    \overline{T}_{\mathrm{succ}}=
    \frac{1}{S}\sum_{i:y_i=1} t_i.
    \label{eq:real-world-metrics}
\end{equation}
Execution time covers physical motion, pauses, and corrections, not
model inference latency. $\overline{T}_{\mathrm{succ}}$ excludes failed
and timed-out trials, so it should be read alongside SR. Mean SR and
$\overline{T}_{\mathrm{task}}$ average the three task-specific success
rates and successful-execution means, respectively, with equal weights.
Time saved relative to $\pi_{0.5}$ is
$100(1-\overline{T}_{\mathrm{task}}/\overline{T}_{\mathrm{task}}^{\pi_{0.5}})$\%.
This differs from pooling successful trials, which weights tasks by
their method-dependent success counts.

\Needspace{20\baselineskip}
\subsection{Results and Failure Analysis}
\label{sec:real-world-results-details}

Table~\ref{tab:real-world-counts} gives mean successful execution times
and the success counts underlying Figure~\ref{fig:real-world-recordings}
and Table~\ref{tab:real-world-results}. CLEAR succeeds in
62 of 90 trials overall, compared with 49 for $\pi_{0.5}$ and 42 for
LaWAM. Its average success improves by 14.4 and 22.2 percentage points,
respectively. All methods remain least successful on the drawer task.

\begin{table}[!htbp]
\centering
\begin{minipage}{\originalcolumnwidth}
    \centering\small
    \begin{tabular*}{\linewidth}{@{\extracolsep{\fill}}llrr@{}}
        \toprule
        Task & Method & Successes & Time (s) \\
        \midrule
        Orange & $\pi_{0.5}$ & 22/30 & 163 \\
        to basket & LaWAM & 21/30 & 158 \\
        & CLEAR & \textbf{26/30} & \textbf{92} \\
        \midrule
        Box & $\pi_{0.5}$ & 19/30 & 178 \\
        to platform & LaWAM & 15/30 & 194 \\
        & CLEAR & \textbf{22/30} & \textbf{97} \\
        \midrule
        Block & $\pi_{0.5}$ & 8/30 & 154 \\
        to drawer & LaWAM & 6/30 & 160 \\
        & CLEAR & \textbf{14/30} & \textbf{86} \\
        \bottomrule
    \end{tabular*}
    \caption{\textbf{Real-world success counts and execution times.}
    Successes gives successful / evaluated trials; time is averaged
    over successful episodes only. All trials use a 200\,s timeout.}
    \label{tab:real-world-counts}
\end{minipage}
\end{table}

\paragraph{Execution time.}
For orange, toothpick-box, and block placement, CLEAR reduces mean
successful execution time by 43.6\%, 45.5\%, and 44.2\% relative to
$\pi_{0.5}$, and by 41.8\%, 50.0\%, and 46.3\% relative to LaWAM.
These comparisons use the method-specific successful subsets in
Table~\ref{tab:real-world-counts}. The equal-task mean is 91.7\,s for
CLEAR versus 165.0\,s and 170.7\,s, saving 44.4\% and 46.3\%, respectively.

\paragraph{Hesitation and corrective motion.}
During evaluation, the baselines frequently pause, hesitate, or make
oscillatory corrections, and even their successful episodes can take
substantial time. These behaviors are consistent with difficulty
selecting a coherent execution path when demonstrations contain widely
varying intermediate motions. They motivate measuring execution time
alongside final task success. The observations support the motivation
for representations of scene changes and action trajectories, although this
comparison alone does not isolate the cause of individual corrections.

\paragraph{Drawer contact.}
The drawer is especially challenging because its large size leaves
substantial surface area exposed to the moving arm. Contact can push
the drawer closed before placement, making the target region
inaccessible. Repeated corrections near the drawer create additional
opportunities for such contact. CLEAR improves success from 26.7\%
for $\pi_{0.5}$ and 20.0\% for LaWAM to 46.7\%, but still fails in
16 of 30 trials. Drawer closure is an observed failure mode; the
aggregate counts do not attribute every failure to this cause.

\end{document}